\documentclass[letterpaper]{article}
\usepackage[preprint]{aaai2027}
\usepackage[hyphens]{url}
\usepackage{graphicx}
\newcommand{\doi}[1]{doi:\url{#1}}
\usepackage{natbib}
\usepackage{caption}
\usepackage{booktabs}
\usepackage{array}
\usepackage{amsmath}
\usepackage{amsfonts}
\usepackage{tikz}
\usetikzlibrary{arrows.meta,positioning}
\newcommand{\RefitCompletionRows}{%
Native & 7 & 0 & 0 & 1 & 8 & 0.81 \\
Tools only & 0 & 0 & 0 & 0 & 0 & 0.00 \\
VLM + evidence & 6 & 0 & 0 & 3 & 9 & 0.94 \\
Always tool & 21 & 1 & 9 & 5 & 36 & 3.76 \\
Selective tool & 19 & 2 & 10 & 1 & 32 & 3.33 \\
}

\newcommand{\RefitContrastRows}{%
Native & 2.52 & [1.62, 3.48] & 24/0 \\
Tools only & 3.33 & [2.32, 4.39] & 32/0 \\
VLM + evidence & 2.39 & [1.38, 3.41] & 26/3 \\
Always tool & -0.43 & [-1.50, 0.62] & 10/14 \\
}

\newcommand{\RefitBudgetRows}{%
Blind retry & 9 & 9 & 9 & 8 \\
Three-answer voting & 7 & 8 & 6 & 6 \\
Suffix restart & 8 & 8 & 7 & 5 \\
VLM + evidence & 8 & 7 & 7 & 5 \\
Always tool & 21 & 22 & 22 & 22 \\
Selective tool & 16 & 19 & 20 & 21 \\
}

\newcommand{\RefitStageRows}{%
\multicolumn{6}{l}{Inclusion ($n=84$)} \\
Native & 35 & 12 & 37 & 37 & 0.73 \\
Tools only & 84 & 35 & 0 & 0 & 1.42 \\
VLM + evidence & 35 & 14 & 36 & 36 & 0.73 \\
Always tool & 84 & 35 & 42 & 66 & 1.92 \\
Selective tool & 84 & 35 & 39 & 62 & 1.87 \\
\multicolumn{6}{l}{Projection ($n=77$)} \\
Native & 1 & 0 & 3 & 69 & 0.01 \\
Tools only & 77 & 66 & 0 & 0 & 1.86 \\
VLM + evidence & 10 & 0 & 13 & 65 & 0.13 \\
Always tool & 77 & 67 & 1 & 66 & 1.90 \\
Selective tool & 77 & 67 & 2 & 67 & 1.92 \\
\multicolumn{6}{l}{Cardiomegaly ($n=75$)} \\
Native & 36 & 0 & 15 & 48 & 0.48 \\
Tools only & 75 & 49 & 0 & 0 & 1.65 \\
VLM + evidence & 36 & 0 & 26 & 54 & 0.48 \\
Always tool & 75 & 50 & 12 & 61 & 1.91 \\
Selective tool & 75 & 50 & 14 & 61 & 1.93 \\
}

\newcommand{\RefitMatchedRows}{%
Native & 0 & 0 & 0 \\
Blind retry & 1 & 0 & 0 \\
Tools only & 58 & 2 & 2 \\
VLM + evidence & 0 & 0 & 0 \\
Always tool & 58 & 2 & 2 \\
Selective tool & 58 & 2 & 2 \\
}

\newcommand{\RefitCostRows}{%
Native & 6,130 & 12.111 & 0 \\
Tools only & 904 & 0.480 & 904 \\
VLM + evidence & 6,130 & 19.461 & 0 \\
Always tool & 3,263 & 7.348 & 0 \\
Selective tool & 6,130 & 12.062 & 0 \\
}

\newcommand{\CarryFailureRows}{%
Later anatomy & 39 \\
Measurement & 13 \\
Decision & 3 \\
Missing reply & 0 \\
Unparsed/illegal reply & 1 \\
Correct continuation & 2 \\
}

\newcommand{\SelectedPromptCompletionRow}{Evidence (dev-selected) & 6 & 0 & 0 & 2 & 8 & 0.82 \\}
\newcommand{\SelectedPromptContrastRow}{Evidence (dev-selected) & 2.50 & [1.48, 3.56] & 27/3 \\}

\newcommand{\CriterionOnlyCompletionRow}{Criterion only & 4 & 0 & 0 & 5 & 9 & 0.96 \\}
\newcommand{\CriterionOnlyCostRow}{Criterion only & 4,221 & 10.322 & 0 \\}
\title{Local Repair and Downstream Reliability in Medical VLMs:\\A Controlled Study}
\author{Vasil Vasilev\textsuperscript{1}, Nikhil Dash\textsuperscript{2},\\
Adolfas Ludwig Baranskis\textsuperscript{3}, Sruthi Susan Kuriakose\textsuperscript{4}}
\affiliations{\textsuperscript{1}Technology School Electronic Systems (TUES)\\
\textsuperscript{2}University College London\\
\textsuperscript{3}LIFV\\
\textsuperscript{4}Independent Researcher}
\begin{document}
\maketitle
\begin{abstract}
Medical vision-language models answer sequences of questions about chest X-rays. We study whether correcting one wrong answer helps them answer the remaining questions correctly. Using MedGemma-4B and Qwen2.5-VL-7B on CXReasonBench, we separate target repair, subsequent-answer correctness, and whole-chain completion. On 90 matched cases, tools repair 61/85 initially wrong first-anatomy answers for MedGemma and 59/78 for Qwen. MedGemma gains four correct continuations and loses one; Qwen gains none and loses two. All seven newly completed Qwen chains already had correct continuations. Individual later answers can nevertheless improve inside continuations that remain incorrect. A post-review whole-anatomy oracle supplies every preceding benchmark anatomy answer while retaining other model-generated history. Against canonical-native replay, measurement correctness changes from 21 to 21/90 for MedGemma and 23 to 28/90 for Qwen; both primary patient-cluster intervals include zero. These results establish neither no effect nor a model difference. On 236 supported cases, direct answer selection completes more chains than native generation or the tested evidence prompts, but querying before selection costs more without an established full-cohort completion advantage. Completion gains must therefore be distinguished from downstream gains and consistency from independent verification. Low completion, benchmark design exposure, post-results analyses, parser limitations, and unfinished anatomical and semantic validation preclude deployment claims.
\end{abstract}
\section{Introduction}
\label{sec:intro}
Assessing an enlarged heart on a chest X-ray involves locating boundaries, comparing widths, and applying a diagnostic criterion. A model can identify a boundary correctly yet compare widths incorrectly, or reach a correct final decision despite earlier errors. Final labels and plausible explanations alone therefore do not establish reliable intermediate answers \citep{li2023llavamed,yan2025medhalltune,chang2025medheval}.

Our question is whether correcting an intermediate answer improves the answers that follow it. CXReasonBench's Path~1 asks about initial diagnosis, criterion, anatomy, measurement or recognition, and final decision; some tasks repeat anatomy questions or refine the criterion \citep{lee2025cxreasonbench}. We change one answer in a saved model history, preserve its earlier context, and let the model continue without further intervention. We also test a reference-conditioned control that replaces the entire preceding anatomy block, rather than treating one corrected answer as complete localization.

Four endpoints answer different questions. \emph{Target correctness} evaluates the intervened-on answer. \emph{Continuation correctness} requires every answer after the target to be correct, excluding the target. \emph{Target-to-final correctness} additionally requires a correct target. \emph{Whole-chain completion} requires all evaluated answers, including earlier ones, but excludes initial diagnosis. Repairing a chain's only wrong answer can therefore complete it without changing any later answer. Conversely, an individual later answer can improve while the continuation remains incorrect.

\begin{figure*}[t]
\centering
\begin{tikzpicture}[
  font=\sffamily\small,
  flow/.style={-{Latex[length=1.6mm]},draw=black!60,line width=0.65pt},
  metric/.style={draw=black!45,fill=white,rounded corners=1.5pt,
    minimum width=19mm,minimum height=11mm,align=center,inner sep=3pt},
  head/.style={font=\sffamily\small\bfseries,align=center},
  textcell/.style={align=center,inner sep=1pt}
]
\definecolor{repairteal}{RGB}{28,94,104}
\fill[black!4,rounded corners=2pt] (3.65,0.15) rectangle (17.2,1.55);
\fill[repairteal!8,rounded corners=2pt] (3.65,-1.55) rectangle (17.2,-0.15);
\node[head] at (4.85,1.94) {Answer source};
\node[head] at (7.65,1.94) {Target correct};
\node[head] at (11.1,1.94) {Continuation};
\node[head] at (15.45,1.94) {Target to final};
\node[draw=black!55,fill=white,rounded corners=2pt,
  text width=25mm,minimum height=25mm,align=center,inner sep=4pt]
  (shared) at (1.45,0) {\textbf{Shared context}\\[3pt]
  90 matched cases\\Three tasks\\[3pt]Same X-ray and\\earlier answers};
\node[textcell] (native) at (4.85,0.85) {\textbf{Native}\\MedGemma};
\node[textcell,text=repairteal] (tool) at (4.85,-0.85) {\textbf{Intervention}\\Tool selection};
\node[metric] (nt) at (7.65,0.85) {\textbf{5 / 90}};
\node[metric,draw=repairteal,text=repairteal] (tt) at (7.65,-0.85) {\textbf{66 / 90}};
\node[textcell,text width=30mm] (nc) at (11.1,0.85) {MedGemma continues\\No further tools};
\node[textcell,text width=30mm] (tc) at (11.1,-0.85) {MedGemma continues\\No further tools};
\node[metric,minimum width=24mm] (no) at (15.45,0.85) {\textbf{2 / 90}\\correct sequences};
\node[metric,minimum width=24mm,draw=repairteal,fill=repairteal,text=white]
  (to) at (15.45,-0.85) {\textbf{7 / 90}\\correct sequences};
\draw[draw=black!60,line width=0.65pt] (shared.east) -- (3.25,0);
\draw[flow] (3.25,0) |- (native.west);
\draw[flow] (3.25,0) |- (tool.west);
\foreach \a/\b in {native/nt,nt/nc,nc/no,tool/tt,tt/tc,tc/to}
  \draw[flow] (\a.east) -- (\b.west);
\node[align=center,font=\sffamily\small] at (10.4,-1.93)
  {Tools change only the target answer; earlier answers stay fixed.};
\end{tikzpicture}
\caption{Matched-prefix intervention on the 90-case MedGemma panel. Both branches start from the same saved context within each case. Target-to-final correctness requires the target and every later answer to be correct; it excludes earlier answers. Target repair leaves most remaining sequences incorrect. Table~\ref{tab:matched90-continuations} separately reports paired continuation correctness, which excludes the target, for both models.}
\label{fig:pipeline}
\end{figure*}
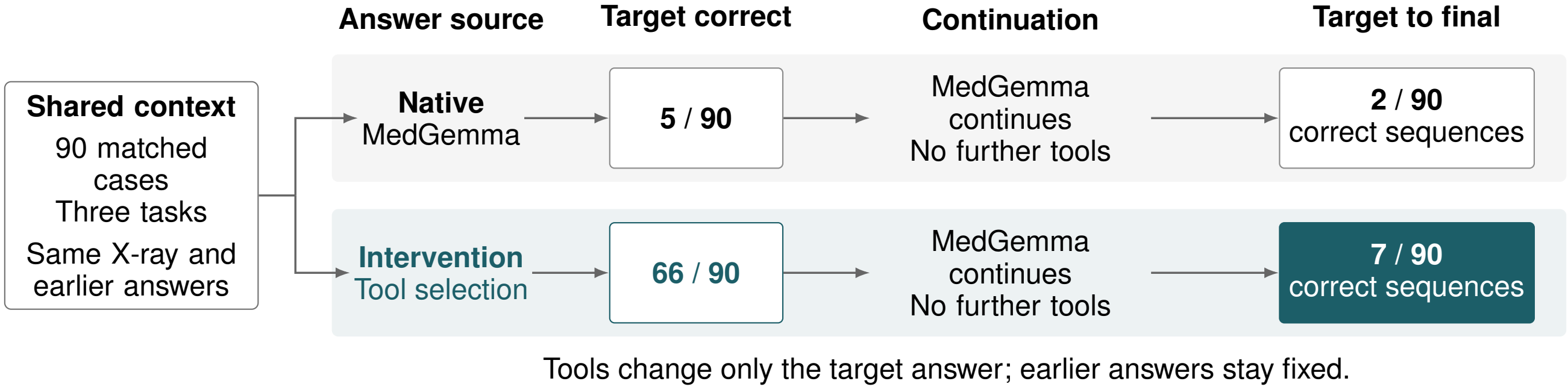

We organize the study around three questions. \emph{RQ1} asks what changes downstream of anatomy correction, using paired continuations, individual stages, and a whole-anatomy oracle. \emph{RQ2} compares model selection from tool evidence with direct selection by fixed rules and audits local gate changes. \emph{RQ3} quantifies the cost of querying before selection. Figure~\ref{fig:pipeline} illustrates the first-answer comparison. Our contribution is the controlled separation of these observable outcomes, not a test of whether explanations reveal internal reasoning.

\section{Related Work}
\paragraph{Medical VLMs and grounded evaluation.}
MIMIC-CXR supports medical image--text research \citep{johnson2019mimic}; LLaVA-Med adapts multimodal instruction following to biomedicine \citep{li2023llavamed}. MedHallTune addresses hallucinations, while MedHEval distinguishes visual, knowledge, and context errors \citep{yan2025medhalltune,chang2025medheval}. ReXTrust assesses finding-level hallucination risk and RadFlag checks claims across sampled reports \citep{hardy2025rextrust,zhang2024radflag}. These approaches motivate evaluating more than a final label.

CXReasonBench organizes diagnostic steps as questions; its Path 2 provides structured guidance and can test transfer to another case \citep{lee2025cxreasonbench}. We instead compare the same case after changing answers in its saved Path-1 history. Reference correctness never stops our generation. CXReasonAgent compares model-generated dialogues with ground-truth histories supplied at every turn \citep{lee2026cxreasonagent}; our interventions retain non-target model history, including its errors.

\paragraph{Intervention, verification, and tools.}
Intervention-based reasoning evaluation is established: \citet{lanham2023faithfulness} alter chains of thought and examine subsequent outputs. We evaluate answer correctness, not internal faithfulness. Chain-of-Verification separates generation, verification, and revision \citep{dhuliawala2023chainofverification}; self-correction can fail without external feedback \citep{huang2024selfcorrect}. Error localization and correction are distinct \citep{tyen2024llms}, and Graph of Thoughts represents dependencies between steps \citep{besta2024graph}. ReWOO separates reasoning from tool observations to reduce repeated prompting \citep{xu2023rewoo}. We hold evidence-producing tools fixed while comparing decision interfaces and their downstream histories.
\section{Method}
\label{sec:method}
A queried VLM receives the current question, X-ray, and complete accepted image--text history. This preceding history is the \emph{prefix}. Correctness means agreement with the benchmark reference under the frozen scorer, not independently established anatomical or clinical validity.

A benchmark-correct anatomy answer can request ``Need new options.'' That answer identifies a missing candidate, not completed localization. The next panel follows the benchmark's fixed question sequence. We preserve that sequence rather than introducing adaptive image retrieval.

\subsection{Answer selection and context}
Weights remain fixed. Conditions within each model share its saved initial diagnosis and evaluate criterion, any refinement, anatomy, measurement, and final decision. Changing an accepted answer changes subsequent context without regenerating earlier answers.

A \emph{gate} either selects a conclusive set of displayed options or declines to select. Table~\ref{tab:policy-definitions} defines the five policies. Selective-tool queries first: agreement preserves the model's response and wording; replacement inserts the gate's option letters and text. Agreement can preserve an incorrect answer and is not independent verification.

\begin{table}[t]\centering\small
\begin{tabular}{l>{\raggedright\arraybackslash}p{5.4cm}}\toprule
Policy & Answering rule\\\midrule
Native & Query the model without tool evidence.\\
Tools-only & Use the gate selection; stop if inconclusive.\\
VLM + evidence & Query with tool evidence; accept the model's answer.\\
Always-tool & Use a conclusive gate without querying the model; otherwise query the model.\\
Selective-tool & Query first. Replace only if a conclusive gate disagrees; otherwise retain the response.\\\bottomrule
\end{tabular}
\caption{Five policies at evaluated turns, after the shared initial diagnosis. A conclusive gate selects displayed options. In target-only studies, all later questions use the model alone. Corrected-evidence prompts are described separately.}
\label{tab:policy-definitions}
\end{table}

\subsection{Evidence and dependencies}
The publicly pretrained ChestX-Det model predicts regions through TorchXRayVision without local fine-tuning \citep{cohen2021torchxrayvision}. Task-specific adapters compare predictions with all displayed outlines, not a reference-selected candidate. Tools and VLM use the same radiograph but compute outputs separately.

Three tasks have visual adapters. Inclusion compares lung regions and six boundary margins to assess whether required structures are visible; an inconclusive margin does not establish cropping. Projection compares lung/scapula regions and overlap for PA/AP assessment. Cardiomegaly compares heart/chest candidates against heart and lung-span geometry. Lung span is a proxy for inner chest width, not an independently measured cardiothoracic ratio.

Criterion/refinement gates match option text to diagnostic rules without images. Later anatomy gates require compatible earlier tool selections. The final gate applies a rule to the \emph{accepted measurement}: consistency with a wrong input can yield a wrong decision. The nine tasks without visual adapters fall back to the model, or stop under tools-only.

\subsection{Development fitting}
Thresholds and gate enablement are frozen after fitting. Each task contributes ten development cases; visual gates use the 30 supported-task cases. Anatomy thresholds maximize answered turns subject to zero incorrect development selections and coverage of at least three patients; ties favor stricter thresholds. Later anatomy fitting requires a correct preceding selection. This fitting constraint is not an evaluation guarantee.

Measurement gates make no direct evaluation selections: Inclusion and Cardiomegaly lack sufficient development support; Projection is enabled but never conclusive. Appendix protocols retain search, calibration and support details. File hashes identify the frozen policy and inputs.
\section{Experimental Setup}
\label{sec:experiments}
Table~\ref{tab:cohorts} maps the overlapping cohorts to their comparisons.

\begin{table*}[t]\centering\normalsize
\renewcommand{\arraystretch}{1.12}
\begin{tabular}{>{\raggedright\arraybackslash}p{3.4cm}rl>{\raggedright\arraybackslash}p{9cm}}\toprule
Claim / evaluation & Cases & Model(s) & Comparison and scope\\\midrule
Single-answer repair & 90 & Both & Native versus first-anatomy-only; matched cases, model-specific prefixes\\
Whole-anatomy oracle & 90 & Both & Saved native, canonical-native and full reference-anatomy histories; measurement primary\\
Full-policy completion & 236 & Both & Shared policies including corrected evidence; MedGemma component additions\\
Broad-task completion & 904 & MedGemma & All 12 tasks; original/development-selected evidence prompts, not corrected evidence\\
Extension consistency & 146 & Both & Additional Qwen policy runs; existing MedGemma records reused\\
Earlier target study & 75 & MedGemma & Six first-anatomy conditions on all evaluation Cardiomegaly cases\\
Fixed-call budgets & 161 & MedGemma & Inclusion/Projection; fixed allocation order and original evidence prompt\\
Measured case time & 15 & MedGemma & Always versus selective; three repeats, two feature modes, 180 trials\\
Measurement / wording controls & 90 / 236 & Qwen & Measurement-answer oracle and accepted-answer normalization; not clinical measurements\\\bottomrule
\end{tabular}
\caption{Claim-to-evaluation map. Both denotes MedGemma and Qwen. These are overlapping cohorts, not independent replications. The 236 supported cases lie within 904 and comprise 75 Cardiomegaly plus 161 Inclusion/Projection cases. The initial 90 and additional 146 partition cases but share 31 patients. The earlier 75-case study and matched-90 panel share 30 Cardiomegaly cases.}
\label{tab:cohorts}
\end{table*}

\subsection{Cohorts, models, and information access}
All 1,200 benchmark cases informed architecture and features before fitting. Development takes the first ten entries per task without outcome ranking: 120 cases from 75 patients. Excluding 176 remaining cases that share a development patient or original-image hash leaves 904 cases from 419 patients. This separates fitting patients, not design exposure.

The supported cohort contains 236 cases from 149 patients; nine other tasks contribute 668 cases. Both models' first-anatomy and whole-anatomy comparisons use the same outcome-unranked sample of 30 cases per supported task (90 cases, 75 patients). The later MedGemma matched-90 study is post-results and overlaps the earlier 75-case Cardiomegaly study by 30 cases. The post-results Qwen policy extension covers the remaining 146 supported cases from 105 patients, with cases and analyses fixed before inference. Its partitions share 31 patients; MedGemma partition comparisons reuse existing records.

MedGemma-4B \citep{sellergren2025medgemma} and Qwen2.5-VL-7B-Instruct \citep{bai2025qwen25vl} run on NVIDIA GB10 with BF16, 1024-pixel inputs, complete image--text history, and a 4,096-new-token cap. Ordinary decoding is deterministic; voting and restart sample alternatives. Appendix protocols preserve prompts and sampling settings verbatim.

Ordinary generation has questions, images and development references, not evaluation answers. The separate anatomy oracle receives only preceding anatomy references; the separate measurement oracle receives a measurement reference, never a final reference. Outputs are sealed before local scoring. Reference correctness never stops generation. Exact-request reuse requires identical model/settings, questions, complete histories, and image bytes and order.

\subsection{Paired anatomy interventions (RQ1)}
\paragraph{First answer.}
Selective keep-or-replace acts once at the first anatomy question; all later gates are disabled. Each model's two branches share its own earlier native history, including errors. Prefixes match within a model, not across models. No case is selected by earlier correctness. A new complete chain with an already-correct native continuation repairs an isolated target; other chain gains also require downstream changes.

\paragraph{Whole anatomy.}
After results and reviews were known, we fixed a separate reference-conditioned experiment on all 90 cases per model. A retains saved native measurement/final answers. B canonically renders every preceding anatomy answer while preserving its parsed choices. C supplies every preceding benchmark anatomy answer in the same format. Initial diagnosis, criterion/refinement answers, other content, questions and candidate images stay fixed. B and C generate measurement and then final decisions without gates or either outcome reference.

All 90 cases reconstruct validly, with 154 anatomy turns per model and no normalization failures or missing requested panels. Both parsers must agree on legal, nonempty native choices; otherwise the protocol retains and flags the original response. Fixed six-case pilots remain in the cohort. Fresh reproductions, request replay and output seals precede scoring. C supplies benchmark choices, not validated anatomy or a deployable tool.

\subsection{Policies and controls (RQ2)}
Whole-policy comparisons allow histories to differ; only same-history audits isolate local gate changes. On 236 MedGemma cases, criterion-only uses native generation after criterion/refinement gates. Criterion + anatomy adds anatomy gates but disables the final gate. Comparing this condition with always-tool isolates adding the final check: preceding histories match, and measurement gates select nothing.

Evidence prompts provide geometry, option-linked overlap scores, gate settings, rules and predicted-region images, but withhold the selected option tuple. The model still chooses options. Original and development-selected prompts retain an X-ray-only system instruction. Corrected evidence permits tools and rules with the same payload and initial diagnosis; it covers supported cases, not the broad 904-case or budget runs.

A same-history audit compares 1,322 queried/accepted selective-tool answers per model (2,644 repeated turns, not independent patients). Separate Qwen controls replace only a measurement answer before regenerating the final decision, or normalize criterion/refinement answers before ungated measurement and final generation. Their protocols, retained parser exceptions and results are in the Appendix; they are distinct from the anatomy oracle.

\subsection{Cost, scoring, and uncertainty}
RQ3 compares fixed-call allowances on 161 Inclusion/Projection cases and whole-case MedGemma time on 15 cases: three repeats, two policies and two feature modes yield 180 trials. Logical calls include initial diagnosis and cache reuse. Timing uses fresh requests, includes gates and recomputed tool work, but excludes loading/warm-up; neither calls nor tokens establish latency on another model.

One frozen option scorer handles all policies and multi-letter answers. All required answers must be correct for a stage block; completion additionally requires earlier evaluated blocks, excluding initial diagnosis. Stopped, missing, unparsed and capped outputs stay in denominators. A block with no later anatomy turn is not applicable, not a success. Parser flags are not independently adjudicated semantic errors.

Task-macro rates weight tasks equally. Patient-cluster bootstrap intervals resample all cases from each patient together. The first-anatomy MedGemma continuation contrast uses 100,000 draws (seed 20261120); its sparse outcomes remain descriptive. The two whole-anatomy C--B measurement contrasts form a separate primary family: 100,000 draws/model (seeds 20261205/20261206), 95\% intervals and 97.5\% Bonferroni sensitivity intervals. Other anatomy-oracle contrasts are exploratory; task/history strata are descriptive. Older seven-, six-, and three-contrast families remain separate. None controls error paper-wide, removes design exposure, or tests a model interaction.

\paragraph{Data use.}
We follow data-access and research-use terms \citep{lee2025cxreasonbench,johnson2019mimic,nguyen2022vindr}. No new patient data were collected.
\section{Results}
\label{sec:results}
\subsection{Single-answer repair and later outcomes (RQ1)}
On 90 matched cases, tools repair 61/85 initially wrong MedGemma targets and 59/78 Qwen targets (Table~\ref{tab:matched90-continuations}). MedGemma target correctness rises from 5 to 66, but only seven target-to-final sequences are correct (Figure~\ref{fig:pipeline}). Correct continuations conditional on repair occur in \mbox{5/61 MedGemma} and \mbox{11/59 Qwen} cases. Neither model harms a target; later harm remains possible.

\begin{table*}[t]\centering\normalsize
\renewcommand{\arraystretch}{1.12}
\begin{tabular}{lrrrrrr}\toprule
 & Initially wrong & \multicolumn{4}{c}{Paired continuation correctness} & Whole-chain completion\\
Model & targets repaired & C$\to$C & C$\to$W & W$\to$C & W$\to$W & Native $\to$ intervention\\\midrule
MedGemma & 61/85 & 3 & 1 & 4 & 82 & 2 $\to$ 7\\
Qwen & 59/78 & 11 & 2 & 0 & 77 & 0 $\to$ 7\\\bottomrule
\end{tabular}
\par\medskip
\begin{tabular}{lrrrrr}\toprule
 & & \multicolumn{2}{c}{MedGemma} & \multicolumn{2}{c}{Qwen}\\
Post-target block & Cases & Native $\to$ intervention & Gains / losses & Native $\to$ intervention & Gains / losses\\\midrule
Remaining anatomy & 64 & 10 $\to$ 9 & 1 / 2 & 7 $\to$ 5 & 0 / 2\\
Measurement & 90 & 23 $\to$ 24 & 6 / 5 & 23 $\to$ 24 & 4 / 3\\
Final decision & 90 & 60 $\to$ 61 & 3 / 2 & 33 $\to$ 32 & 9 / 10\\\bottomrule
\end{tabular}
\caption{Descriptive first-anatomy outcomes on the same 90 cases per model. Above: C means every post-target answer is correct; W means at least one is wrong. Repair denominators include initially wrong targets only. Whole-chain completion also requires correct earlier evaluated answers and target, excluding initial diagnosis. Below: each block requires all its answers correct. Remaining anatomy excludes the target and covers only the 64 cases with another anatomy turn; the other 26 are not applicable, not counted as correct. Paired stage outcomes come from the same saved single-answer interventions, not full-policy comparisons.}
\label{tab:matched90-continuations}
\end{table*}

\paragraph{Completion and continuation are different outcomes.}
MedGemma correct continuations rise from four to seven: three persist, four improve and one is damaged (+3.33 task-macro points, exploratory 95\% interval [$-1.23$, 8.60]). Two gains occur in Inclusion and two in Cardiomegaly. Its five new complete chains comprise four continuation gains and one isolated-target repair. Qwen continuations fall from 13 to 11: none improves and two are damaged. All seven new complete chains preserve already-correct continuations; four other preserved continuations retain earlier errors. Neither model loses a previously complete chain. These sparse pairs establish neither no effect nor a model difference.

\paragraph{The conjunction can hide changed answers.}
Measurement correctness rises from 23 to 24 for each model, with different gains/losses (lower panel of Table~\ref{tab:matched90-continuations}). Qwen has nine improved and ten damaged final decisions despite no newly correct entire continuation. Its Projection measurements rise from 0 to 2/30 and final decisions from 6 to 10/30 while continuation correctness stays zero. Task-level pairs are in Table~\ref{tab:matched90-stage-details}.

\paragraph{A correct request is not completed localization.}
Of 61 MedGemma repairs, 41 request more options (16 request-only, 25 mixed). None has a correct continuation: 39 first fail at later anatomy, two at measurement. The 20 no-request repairs have four continuation gains/one loss. Qwen's 34 request-containing repairs all next fail at anatomy; its 25 no-request repairs have zero gains/two losses. These outcome-selected groups face different later questions, not a causal intervention on requesting (Table~\ref{tab:matched90-request-strata}). The earlier 75-case MedGemma study remains separate: 58 repairs and two correct target-to-final sequences.

\subsection{Whole-anatomy reference control}
Supplying all preceding benchmark anatomy answers does not establish a measurement advantage over canonical-native replay (Table~\ref{tab:whole-anatomy}). MedGemma stays at 21/90, with seven gains and seven losses; Qwen rises from 23 to 28/90, with seven gains and two losses. Both nominal and two-primary sensitivity intervals include zero. This neither establishes equivalence nor shows that either model cannot use anatomical information.

\begin{table*}[t]\centering\normalsize
\renewcommand{\arraystretch}{1.12}
\begin{tabular}{llrrrrrl}\toprule
Endpoint & Model & A & B & C & Gains & Losses & C--B change, pp [95\% CI]\\\midrule
Measurement & MedGemma & 23 & 21 & 21 & 7 & 7 & $+0.00\ [-8.15,8.10]$\\
Measurement & Qwen & 23 & 23 & 28 & 7 & 2 & $+5.56\ [-0.76,12.29]$\\
Final decision & MedGemma & 60 & 67 & 64 & 5 & 8 & $-3.33\ [-11.19,4.51]$\\
Final decision & Qwen & 33 & 32 & 41 & 14 & 5 & $+10.00\ [0.46,19.80]$\\
\bottomrule\end{tabular}
\caption{Whole-anatomy control on 90 cases/75 patients per model. A: saved native; B: canonical-native anatomy; C: all preceding benchmark anatomy answers in the same format. Gains/losses compare C with B, not A. The two primary measurement contrasts have 97.5\% Bonferroni sensitivity intervals: MedGemma $[-9.33,9.34]$, Qwen $[-1.52,13.38]$ points. Final contrasts are exploratory; their intervals are nominal. The oracle supplies reference choices, not validated anatomy or a practical policy.}
\label{tab:whole-anatomy}
\end{table*}

The representation control matters. Against saved native measurement correctness of 23/90 for both models, B produces five gains/seven losses for MedGemma and seven gains/seven losses for Qwen. Equal totals need not mean unchanged answers. Canonicalization preserves choices but can remove explanations; B--A is not necessarily a pure style effect.

For ungated final decisions, C versus B yields five gains/eight losses for MedGemma and 14 gains/five losses for Qwen. Qwen's +10.00-point nominal interval [0.46, 19.80] is positive, but is an exploratory secondary result, not multiplicity-protected measurement confirmation. The final model sees both changed anatomy and its generated measurement, so this does not isolate mediation through measurement.

Under C, measurement counts for Inclusion/Projection/Cardiomegaly are 14/1/6 out of 30 per task for MedGemma and 19/2/7 for Qwen. The scorer extracts no selected option in six and eight oracle measurement responses, respectively, and zero and 25 final responses. All remain included. A supplementary AI-agent review of the 25 Qwen final responses found only ratio values, with no expressed PA/AP or Yes/No decision: partial answers, not demonstrated semantic reasoning errors. The review did not use reference answers, change scores or calculate corrected accuracy (Appendix~\ref{sec:parser-audit}). Appendix Tables~\ref{tab:anatomy-oracle-measurement}--\ref{tab:whole-anatomy-quality} give full pairs, task/history strata and quality accounting.

\subsection{Component additions and decision interfaces (RQ2)}
On 236 supported MedGemma cases, criterion-only completes four chains versus seven natively (Table~\ref{tab:policy-comparison}). Adding anatomy gates raises completion to 23, with 20 gains/one loss: +7.91 task-macro points [4.37, 11.71]. Adding the final gate raises it to 31, with eight gains/no losses: +3.27 points [1.08, 5.93]. Both intervals remain positive under the seven-comparison sensitivity. The latter comparison has identical pre-final histories and no direct measurement selections: these are final repairs on already-correct histories, not improved measurements or standalone independent component effects.

\begin{table*}[t]\centering
{\normalsize
\renewcommand{\arraystretch}{1.12}
\begin{tabular}{lrrrr}
\toprule
& \multicolumn{2}{c}{MedGemma ($n=236$)} & \multicolumn{2}{c}{Qwen ($n=236$)}\\
Condition & Complete & Task-macro (\%) & Complete & Task-macro (\%)\\\midrule
Native & 7 & 2.78 & 1 & 0.40\\
Fixed-system evidence & 6 & 2.38 & --- & ---\\
Corrected evidence & 9 & 3.57 & 12 & 4.76\\
Criterion only & 4 & 1.59 & --- & ---\\
Criterion + anatomy & 23 & 9.50 & --- & ---\\
Always-tool & 31 & 12.77 & 40 & 16.42\\
Selective-tool & 31 & 12.85 & 45 & 18.79\\\bottomrule
\end{tabular}}
\caption{Whole-chain completion on the same 236 cases (84 Inclusion, 77 Projection, 75 Cardiomegaly). Complete is a count; task-macro gives each task equal weight. Read the MedGemma ablation from criterion only to criterion + anatomy to always-tool: the last step adds only the final check. Dashes mean not evaluated, not zero. Fixed-system evidence retains the X-ray-only instruction; corrected evidence permits tool information. Both leave option selection to the model.}
\label{tab:policy-comparison}
\label{tab:components-models}
\end{table*}

Direct selection completes more supported chains than native generation and the tested evidence prompts: always/selective complete 31/31 for MedGemma and 40/45 for Qwen, versus seven and one natively. Corrected evidence completes 9/236 and 12/236. For MedGemma, permitting evidence exceeds original evidence by +1.19 points [$-0.42$, 3.07]; always-tool exceeds corrected evidence by 9.19 [5.68, 12.91]. The corresponding Qwen gap is 11.66 [7.56, 15.91], retained under extension multiplicity sensitivity. This compares interfaces and resulting histories: a conclusive gate removes a selection decision that evidence prompting leaves to the model.

Across 904 MedGemma cases, native/always/selective complete 8/36/32 chains. This broader comparison includes nine unsupported tasks and uses the original evidence interface, not corrected evidence. Tools-only stops on every case because its coverage is incomplete. Full counts and stage outcomes remain in the Appendix.

\subsection{Consistency checks and additional controls}
The same-history final-gate audit records 47 repairs/29 harms for MedGemma and 68/six for Qwen (Table~\ref{tab:stage-transitions}). All 29 MedGemma harms follow wrong accepted measurements. This dependence follows from construction when parsing is correct and the rule is determinate and reference-compatible. Replaying those actual contexts with the benchmark measurement makes the rule select the reference final answer in all 29, without model inference. The empirical finding is the frequency/direction of replacements, not a new independent association. These are not 29 lost complete chains: each already has a wrong measurement. No harmful criterion/anatomy replacement is observed in this audit under the frozen scorer.

The separate Qwen measurement-answer oracle raises final correctness from 88 to 127/236 native histories (71 gains/32 losses), although completion stays at one because only one prefix is entirely correct. On 90 first-anatomy-intervention histories, final correctness rises from 32 to 41 (20 gains/11 losses); seven complete chains hide two gains/two losses. These are not the whole-anatomy intervention, despite coinciding aggregate final counts. Criterion-only representation control changes measurement 76$\to$73/236, final 109$\to$110, and completion 36$\to$33. Full intervals, normalization exceptions and common-format contrasts remain in Tables~\ref{tab:prefix-outcomes}--\ref{tab:prefix-secondary}.

\subsection{Query-first cost and completion (RQ3)}
Querying before conclusive selection adds calls by construction. Selective/always use 1,558/710 calls on 236 Qwen cases (2.19 times), and 6,130/3,263 calls plus 12.062/7.348 million tokens on 904 MedGemma cases (1.88/1.64 times). MedGemma median case times are 31.38/12.92 seconds with recomputed features and 31.22/12.66 with reused features: ratios of medians of 2.4--2.5, not paired mean speedups or Qwen/deployment latency.

The full-236 Qwen completion difference is +2.37 points [$-1.47$, 6.25], with 14 gains/nine losses; its initial advantage reverses numerically in the additional 146 cases. MedGemma's equal totals of 31/236 (13.1\% pooled) hide ten gains/ten losses. Neither superiority nor equivalence is established. Always-tool leads at the tested fixed-call allowances on 161 Inclusion/Projection cases, not necessarily under other allocations. Complete budgets, partitions and timing results remain in the Appendix.
\section{Discussion}
\paragraph{Match the endpoint to the claim.}
Whole-chain completion does not identify which answers improved. The seven Qwen first-target gains demonstrate isolated-target repair; paired stage counts show that later answers can also change inside incorrect continuations. Report target, individual stages, continuation and chain outcomes together, including losses. Sparse continuation changes and uncertain whole-anatomy measurement effects establish neither a general absence of downstream benefit nor a model ranking.

\paragraph{Control representation and information scope.}
The whole-anatomy oracle supplies all benchmark choices, not just one corrected target. Its canonical-native control changes answers even when aggregate accuracy is unchanged. Earlier first-target measurements were 23$\to$24/90 for both models, but subtracting those results from the new oracle does not isolate later anatomy: the first intervention was imperfect at its target and used different answer representations. Earlier model errors remain, and references are not independently validated anatomy.

\paragraph{Consistency is not independent verification.}
A rule checks consistency with its accepted measurement, not that measurement's accuracy. Its potential to propagate errors follows from construction; the audit measures actual repairs and harms. Logging measurement, queried answer and replacement together makes this dependence visible. Abstention or human review for uncertain measurements is a separate policy question, not a safeguard validated here.

Evidence prompting receives candidate-linked overlaps and gate settings but still requires model selection. Direct selection removes that decision at conclusive gates. The gap therefore concerns the tested interfaces, not a general inability to use tool evidence. Lower measured cost likewise establishes neither accuracy equivalence nor latency on another model. Lower cost is not sufficient for deployment.

\section{Limitations and Future Work}
We test two small frozen models, one benchmark and three visually supported tasks out of twelve. Qwen is not a second medically specialized model. Benchmark-wide design exposure, post-results/post-review studies and overlapping cohorts limit generalization. Patient-separated fitting does not remove design exposure; uncertainty intervals do not account for it. No model-interaction test or paper-wide error control is claimed.

Benchmark QA pairs derive from automated segmentation, measurements and rules; its authors report expert review of masks \citep{lee2025cxreasonbench}. That does not independently validate our ChestX-Det outputs, geometric proxies or scorer. Agreement between related automated pipelines is not independent anatomical validation. A correct candidate request is not localization, and request strata face different later questions. Criterion gates match image-free rules; measurement gates make no direct selections. Both oracles supply benchmark options, not validated continuous measurements or practical policies.

Human review remains incomplete. The unannotated anatomy packet contains 45 patients, 15 per task, selected by fixed hash without outcome ranking. Candidate agreement would not validate PA cardiac and inner-chest widths; semantic correctness requires a separate response review, with disagreements and unassessable cases retained. The supplementary AI-only parser review diagnoses omitted decisions, not anatomical or clinical correctness; its condition origin was known. Frozen scoring remains primary, and unresolved semantic or clinical validity is not supplied by that review. Computational replay and small preservation checks do not establish robustness to noisy, biased or missing tools; those perturbations were not tested.

Earlier answers, including unscored initial diagnosis, can remain contradictory. Seven MedGemma requests reach the cap in three retained Projection corrected-evidence cases, none complete. The anatomy study also retains an inherited capped MedGemma native measurement and one newly capped canonical-native final response; no newly generated measurement or Qwen request hits the cap. A run on 100 previously inspected VinDr-CXR images exposed one-sided options above the PA threshold, forcing positive adapter decisions \citep{nguyen2022vindr}. It is excluded from rankings and supplies no external validation. Future transfer requires untouched cohorts, frozen adapters/prompts/scoring, and pilots checking complete stages and threshold-spanning options. Present completion rates are too low for clinical use.

\begin{samepage}
\paragraph{Conclusion.}
Direct selection improves supported-cohort completion over native generation and tested evidence prompts, while query-first incurs extra cost without an established full-cohort advantage. Paired outcomes distinguish isolated repairs from downstream changes. The whole-anatomy control adds uncertain measurement effects and a positive exploratory Qwen final-decision contrast, not proof of general reliability. A corrected intermediate answer can make an entire chain correct without improving any of the answers that follow it. Local repair alone does not establish downstream reliability.\par
\end{samepage}
\label{maintext-end}
\clearpage
\label{references-start}

\appendix
\section{Detailed Experimental Protocols}
\label{appendix-start}

These protocols describe two frozen models tested on overlapping subsets of one benchmark. The comparisons answer different experimental questions; they are not independent replications.

\subsection{Cohort and execution separation}

Prior inspection of all 1,200 benchmark cases informed the architecture and features. We later fitted only thresholds and gate enablement on development cases, then froze them before evaluation inference. The patient-disjoint evaluation tests these settings, not a design developed without exposure to the benchmark.

Taking the first ten entries per task without ranking outcomes gives 120 development cases from 75 patients. We exclude 176 remaining cases that share a patient or original-image content hash with development data. The resulting evaluation has 904 cases from 419 patients, with no development patient or image overlap. We retain repeated evaluation patients and account for them in clustered uncertainty estimates.

Supported tasks contribute 84 Inclusion, 77 Projection, and 75 Cardiomegaly cases, totaling 236. The other nine tasks contribute 668. The 161-case Inclusion/Projection cost control and 75-case Cardiomegaly target intervention are subsets of the 904 cases. The initial model-matched subset samples 30 cases per supported task without outcome ranking (90 cases, 75 patients; seed 20261111). The post-results Qwen extension covers the exact complement: 54 Inclusion, 47 Projection, and 45 Cardiomegaly cases (146 cases, 105 patients). Together, the subsets contain 236 cases from 149 patients. They share 31 patients. Expanding the evaluation therefore provides neither an independent cohort nor a remedy for prior benchmark exposure.

Ordinary generation can access public inputs and development reference answers, but not evaluation answers. Two separate reference-conditioned controls alter this boundary explicitly: the whole-anatomy oracle supplies preceding anatomy choices but neither outcome reference; the measurement-answer oracle supplies the measurement answer but never the final reference. We save outputs and their file hashes before scoring. Reference correctness never determines whether generation continues. We reuse cached responses only when earlier text and image context match exactly. Audits check requests, stage order, accepted answers, and budgets.

\subsection{Fitting and freezing the gates}
We fit thresholds on development cases and hold them fixed during evaluation. Each task contributes ten development cases; only the 30 cases from supported tasks fit visual gates. For anatomy, we search region-overlap thresholds and, for Inclusion, the gap between the best and next-best candidate. We select the setting that answers the most turns with no incorrect development selections and coverage of at least three patients. Ties favor stricter thresholds. We fit later anatomy gates only after a correct preceding selection on development data. This zero-error fitting constraint does not guarantee correctness on new cases.

Measurement gates require sufficient development support. Inclusion lacks negative examples, and Cardiomegaly lacks enough finite measurement intervals from PA images, so both gates are disabled. Numeric calibration shifts a geometric estimate to match development answer intervals and records a range covering the observed discrepancies. A gate can select only when this entire range falls within one displayed option. Projection also requires a consistent mapping to the diagnostic rule. Its measurement gate is enabled but never meets the selection conditions during evaluation. The frozen configuration records search grids, fitted values, and support requirements. File hashes identify the policy, fitting inputs, and protocol fixed before evaluation.

\subsection{Shared generator and prompts}

Frozen MedGemma-4B \citep{sellergren2025medgemma} and Qwen2.5-VL-7B-Instruct \citep{bai2025qwen25vl} run on NVIDIA GB10. Within each model, conditions share numerical precision, image resolution, and response-length limit. Every condition retains the complete accepted image--text history; no history images are discarded to fit the workload. Ordinary generation is deterministic. Voting and restart instead sample alternative answers. The frozen configuration records runtime and sampling settings. All conditions process cases in fixed input-list order without prioritizing by correctness.

The shared system prompt is:
\begin{quote}\small
You are a well-trained radiologist answering multiple-choice questions about a chest X-ray. Base your assessment solely on the chest X-ray itself, without considering labels or annotations in the upper corners. Rely purely on anatomical and radiographic features. Provide your response in the format: FINAL ANSWER: [YOUR FINAL ANSWER], including the letter of your choice followed by the selected option (e.g., FINAL ANSWER: (A) Yes). Always state your selected option first, then explain your reasoning if needed.
\end{quote}
VLM + evidence retains this system prompt and adds a user instruction to use supplied measurements, uncertainty, and rules. The structured evidence names the stage, repeats the question, and adds:
\begin{quote}\small
Answer only this current multiple-choice question using its displayed option labels. Do not answer an earlier diagnosis or a different stage. Unknown evidence is not a negative finding.
\end{quote}
This fixed prompt is used in the broad MedGemma five-arm, single-answer, and call-budget comparisons.

Corrected evidence replaces the downstream system instruction with the following text. It retains the shared native initial diagnosis and the same user-side evidence payload:
\begin{quote}
You are a well-trained radiologist answering multiple-choice questions about a chest X-ray. Base your assessment on the chest X-ray, the displayed anatomical candidate outlines when applicable, and any explicitly supplied tool evidence. Do not infer findings from incidental labels or annotations in the upper corners. Tool evidence may be imperfect; treat unavailable or uncertain evidence as unknown, not as a negative finding. Provide your response in the format: FINAL ANSWER: [YOUR FINAL ANSWER], including the letter of your choice followed by the selected option (e.g., FINAL ANSWER: (A) Yes). Always state your selected option first, then explain your reasoning if needed.
\end{quote}

\subsection{Single-answer intervention (RQ1)}

The earlier MedGemma study tests one intervention followed by native generation on all 75 Cardiomegaly cases. Each condition starts from the same saved prefix before the first anatomy question, called the \emph{target}. Six conditions are compared: the five policies defined below and blind retry, which asks the VLM to reconsider its target answer. Tools can intervene only at the target. Tools-only stops if its target evidence is inconclusive; otherwise, like the other conditions, it uses the model alone for later answers. Cases are not selected by earlier correctness. We save and hash all 450 case-condition records before scoring.

We distinguish target correctness, continuation correctness (all answers after the target, excluding it), target-to-final correctness (target and continuation), and whole-chain completion (all evaluated answers, including those before the target but excluding the initial diagnosis). All cohort-level outcomes retain all 75 cases, including stopped runs.

\paragraph{Post-hoc carry-through analysis.}
For targets changed from non-correct to benchmark-correct, we locate the first downstream failure: later anatomy, measurement, decision, missing response, or unparsed/illegal response. Each branch counts once. Selective-tool is the primary descriptive arm. We check other arms separately rather than pooling them.

We use \emph{carry-through} only for the conditional proportion of corrected targets followed by an entirely correct continuation. Its denominator is the corrected-target subgroup, not all cases. We group these cases by earlier criterion correctness and by whether the target requests options, selects candidates, or does both. Saved questions, replies, histories, and image hashes establish whether requested candidates were delivered. This analysis uses the frozen scorer and makes no new inference requests.

\paragraph{Qwen target intervention and preservation checks.}
The Qwen control uses the fixed 90 cases, with 30 per supported task. Each intervention begins at the first anatomy question in Qwen's own saved native history. Selective keep-or-replace applies only at that target; all later gates are disabled. Cases are not selected by earlier correctness. Target, target-to-final, and whole-chain scores retain stopped and unsuccessful cases. We compare each continuation directly with its native counterpart, rather than treating a whole-chain gain as proof of improved later answers.

This study includes 12 initially correct Qwen targets. A separate exact-history replay checks 12 initially correct MedGemma Inclusion targets without new inference. Both checks assess target preservation and the complete continuation. They do not establish protection against every incorrect tool answer.

\subsection{Later matched-90 MedGemma extension}
After inspecting the earlier studies, we specified a MedGemma first-anatomy-only extension on the exact frozen Qwen panel: 90 cases from 75 patients, with 30 per task. Thirty Cardiomegaly cases also appear in the earlier 75-case study. We neither pool these overlapping studies nor treat them as independent confirmation. Model weights, package versions, decoding, prompts, tool thresholds, and the target-only policy are unchanged. Each branch uses MedGemma's own earlier native responses; no earlier answer is corrected and no later gate is enabled. All 90 cases remain in the analysis.

All native histories are reconstructed from exact cached requests without new native inference. Six fresh requests reproduce saved response strings and token counts. Six development smoke cases then pass execution replay before evaluation. The run makes 40 fresh smoke requests and 163 fresh evaluation requests; other requests reuse identical cached contexts. The maximum new evaluation output is 244 tokens, with no cap hits. All 180 native/intervention records pass request/history replay and are sealed before local reference scoring. No evaluation references are supplied during generation. Runtime setup and transfer issues are resolved without changing scientific settings or excluding cases. This is computational validation, not independent human review.

The specified primary endpoint is paired continuation correctness, excluding the target, over all 90 cases. Its exploratory task-macro difference uses 100,000 patient-cluster bootstrap draws with seed 20261120 and an unadjusted 95\% interval. All draws are valid. Secondary target, target-to-final, whole-chain, and task-stratified outcomes are descriptive. Earlier benchmark exposure and post-results selection of this experiment remain outside the interval's coverage.

\subsection{Post-review saved-trace analyses}
The paired downstream-stage and matched-90 request analyses were specified after review, using the existing native and first-anatomy-only records without new inference, threshold changes or exclusions. We rescore every saved answer with the frozen scorer and verify agreement with the original 360 case-arm records. A separate aggregation from original scores reproduces all model/task/stage and request-stratum counts. These checks are computational, not independent semantic adjudication.

Remaining-anatomy correctness requires every anatomy answer after the target to be correct. Only 64 cases have such a turn: 17 Inclusion, 24 Projection and 23 Cardiomegaly. The other 26 are not applicable for this block, not vacuous successes. Full-anatomy correctness includes the target and retains all 90 cases. Measurement and final-decision correctness each have one answer per case. We report paired gains and losses and task strata descriptively, without new significance or interaction tests.

Request strata include only targets changed from wrong to benchmark-correct. An option whose text contains ``Need new options'' defines a request; mixed responses also select a candidate. The controller parser and scoring parser independently reproduce the categories from the accepted and reference options. No other special-option category occurs among these repaired targets. These outcome-selected subgroups are not randomized interventions on requesting behavior.

We also reconstruct the serialized payloads and image lists of 154 anatomy evidence requests per model in the initial 90-case panel. Each matches the frozen provider output, including per-candidate overlap scores keyed by option letter, geometric features, gate settings and predicted-region images. The controller's expected-option tuple is not included. Candidate-level matching information is supplied, so this is not an images-only outline-matching task; selecting the final option set still remains with the model.

\subsection{Post-review whole-anatomy oracle}
\label{sec:whole-anatomy-protocol}
This experiment was specified after earlier results and reviews, then frozen before new inference. It reuses the exact matched 90 cases/75 patients per model, with 30 cases per task, original checkpoints, scorer and inference settings. There is no resampling, threshold fitting, prompt tuning or outcome-based exclusion. Each model retains its own saved native history.

\paragraph{Response-only construction.}
A consists of saved native measurement and final answers. B canonically renders every anatomy answer before measurement while preserving its option set. The controller and scoring parsers must agree on nonempty legal choices and the rendered answer must preserve them; otherwise the original response is retained and flagged. C replaces the same anatomy responses with canonically rendered benchmark-reference choices. The format is \texttt{FINAL ANSWER: (letter) option text}, with multiple choices sorted. Initial diagnosis, criterion/refinement responses, all other non-anatomical content, questions and images remain unchanged. B and C regenerate measurement and then final decisions without gates, using their own generated measurements rather than the saved future answer.

All 90 cases per model reconstruct validly. There are 154 anatomy turns per model, no normalization failures, and no terminal reference request lacking a subsequent panel. Every requested panel already exists in the fixed benchmark graph. Questions, image bytes and image order are preserved; we neither introduce reference-selected images nor generate new branches. The 64 reference request-containing graphs have another anatomy turn, while 26 have only one. This is a fixed-graph history intervention, not an interactive retrieval policy.

An explicit anatomy-only whitelist exports reference choices for C. Neither measurement nor final references enter the inference packet or prompts. Full outcome-reference tables remain separate for local scoring. The oracle is reference-conditioned, not label-blind; supplying benchmark options does not independently validate localization or continuous geometry.

\paragraph{Pilot, execution, and replay.}
The fixed pilot selects two cases per task by hashing seed 20261205, task and case identifier, without outcome ranking. These six cases per model remain in the full cohort. Three saved native measurement requests per model, one per task from the pilot, are freshly reproduced in two preprocessing modes. All six responses and token counts match for each model. A fixed timing rule permits lossless decoded-image caching only when measured request time plus cache preparation is at least 5\% lower; it selects caching for MedGemma and the original path for Qwen. The ordered, small timing comparison includes warm-up effects and is not a general speedup estimate.

Models run sequentially with BF16, full image--text history, 1024-pixel preprocessing, deterministic decoding and the 4,096-token cap. No quantization, offload or history truncation is introduced. Six focused tests on each execution platform and 360 synthetic condition traces check reconstruction, multi-option/request handling, malformed-answer retention, exact-cache replay, tampering and non-leakage of saved future outputs. All 650 image hashes, frozen source files and checkpoint file sets are checked and rehashed after generation.

The B/C branches require 720 logical suffix calls. There are 710 unique fresh experimental requests (350 MedGemma, 360 Qwen), ten exact-request reuses and 12 separate fresh native reproduction requests. Pilot calls are included, not counted again. All 360 B/C condition records are sealed and replayed before scoring. A separate program independently assembles and rescores 1,080 suffix requests across 540 A/B/C case-conditions and reproduces all pooled, task and stratum counts. These are computational checks, not independent semantic judgments.

\paragraph{Endpoints and uncertainty.}
The two primary contrasts are C minus B measurement-block correctness, one per model, retaining all 90 cases. Every case has one measurement and one final turn; block scoring nevertheless requires all applicable answers correct. Secondary contrasts are measurement C--A and B--A, and all three final-decision contrasts. We do not report an ordinary policy-completion metric for oracle-supplied histories.

Patient-cluster bootstrap intervals use 100,000 draws, batches of 1,000, and seeds 20261205/20261206 for MedGemma/Qwen. All draws contain every task and are valid. The statistic weights task rates equally. The two primaries form one family, with nominal 95\% and approximate 97.5\% Bonferroni percentile sensitivity intervals; both are independently reproduced from case-indexed cluster weights. Other intervals are exploratory and unadjusted. This family does not cover the paper's earlier comparisons or correct prior design exposure.

Saved-history strata distinguish entirely correct native anatomy, correct earlier criterion/refinement answers (excluding initial diagnosis), and native/reference request-containing histories. These are descriptive, not randomized groups or model-interaction tests. Missing, stopped, unparsed, illegal-choice and capped outputs are retained. Table~\ref{tab:whole-anatomy-quality} separates inherited native caps from new requests.

\subsection{Five-arm comparison (RQ2)}

\emph{Native} uses the VLM without extra tools or evidence. \emph{Tools-only} selects an answer when its gate is conclusive and stops otherwise. \emph{VLM + evidence} supplies measurements, uncertainty, rules, and predicted-region images, but the model chooses the option. \emph{Always-tool} uses a conclusive gate before querying the model, with model generation as the fallback. \emph{Selective-tool} queries the model first, then keeps or replaces its answer under the rule described in Method.

All tool-assisted conditions use the same tools and evidence calculations. Accepted answers change later context, and final-decision evidence depends on the accepted measurement. VLM + evidence also retains evidence text in its history. These comparisons therefore include the effects of both answer selection and changed context.

\paragraph{Development-selected prompt follow-up.}
We compare three development instructions: the original prompt, an explicit reminder of the task, and an instruction to compare each option with the evidence. Selection uses the highest task-macro completion rate, then depth and anatomy correctness to break ties. Outputs are saved before scoring; a fixed rule resolves any remaining tie. The option-by-option instruction is selected and fixed for evaluation. Only this instruction changes. Initial diagnosis, model, images, context construction, and scorer remain the same. All later answers are regenerated, so histories can differ. The earlier single-answer and budget experiments retain the original prompt.

\paragraph{Criterion-only ablation.}
This MedGemma control tests diagnostic-rule correction without later gates. It uses the always-tool criterion and refinement gates, but the model answers anatomy, measurement, and final questions alone. It retains the same 904 cases, initial diagnoses, model, prompts, decoding, and context construction. Changed accepted text requires fresh later answers; cached replies require an identical complete request. Checks without evaluation labels precede freezing. Outputs are saved and hashed before local scoring. After checking gate use, reconstructed contexts, and call accounting, we compare criterion-only with native and always-tool.

\subsection{Component and full supported-cohort controls}
On 236 supported MedGemma cases, \emph{criterion + anatomy} uses criterion, refinement, and anatomy gates, but disables final-decision gates. Measurement gates make no direct selections. Comparing this condition with criterion-only measures the addition of anatomy gates. Comparing it with always-tool measures the addition of the final check; all accepted histories match before the final question.

\emph{Corrected evidence} uses the system prompt quoted above to permit supplied tools and rules. Initial diagnosis, structured evidence, model settings, and complete history construction remain unchanged. Unlike this intervention, development selection changes only a user prompt and retains the image-only system instruction.

MedGemma runs these added controls on all 236 supported cases. Qwen runs native, always-tool, selective-tool, and corrected evidence on the same cases. The first 90 outputs remain unchanged; the additional 146 are their exact complement. We fix extension cases and analyses before further inference, after observing initial results. Qwen's first-anatomy-only intervention remains a 90-case control. It is not the same intervention as MedGemma's criterion + anatomy policy.

\paragraph{Same-history stage transitions.}
At each evaluated selective-tool turn, we compare the queried model response with the accepted response under the identical preceding history. We count correct-to-correct, wrong-to-correct, correct-to-wrong, and wrong-to-wrong transitions, treating unparsed responses as non-correct. Each model contributes 1,322 paired turns, not independent patients. Always-tool has no queried answer at conclusive gates, so we do not impute one. Whole-policy comparisons can have different earlier histories and do not isolate a single gate's effect.

\subsection{Measurement and representation controls}
We fix these Qwen protocols before their new inference, after earlier benchmark results are known. They are exploratory controls, not evaluation on an unseen dataset.

\paragraph{Measurement-answer oracle.}
An oracle supplies a benchmark answer instead of a tool prediction. We use 236 native histories and 90 first-anatomy-intervention histories, reporting these overlapping sets separately. Each measurement response is either retained, rewritten in a common format with its selected option preserved, or replaced with the reference measurement option. Only the final answer is regenerated, without a final gate.

The common-format control must preserve the selected option set under both the controller parser and the frozen scoring parser. The 31 native and 24 anatomy-intervention responses that fail this check remain unchanged and included in the primary original-versus-oracle analysis. The oracle supplies a benchmark option, not an independently validated continuous measurement.

\paragraph{Accepted-answer representation.}
For 236 selective-tool histories, we hold anatomy and all other preceding inputs fixed and normalize only criterion/refinement response text. Both parsers must retain the original selected options. Measurement and final answers are then generated without gates in both conditions. Normalization changes 169 prefixes; all 67 unchanged prefixes remain included. It can remove explanations as well as change style. Matching selected options does not mean that the full responses convey the same information. Because anatomy is fixed, the control does not test wording's effect on anatomy generation.

\subsection{Call-budget controls and accounting (RQ3)}

A shared native MedGemma sequence provides the baseline for each Inclusion and Projection case. We compare methods under the four additional-call limits in Table~\ref{tab:refit-budgets}, with a separate allowance for each task. Blind retry asks the model to reconsider an anatomy question. \emph{Three-answer voting} samples three independent responses from the same VLM and chooses the most frequent complete valid option set. These are attempts by one model, not votes by different agents. Ties use alphabetical option order; if all responses are invalid, the first is retained. Suffix restart generates a new sequence after the shared initial diagnosis. The three tool-assisted VLM policies receive the same allowances.

Every new attempt and every later answer regenerated from changed context counts toward the allowance. Reusing an identical baseline request adds no cost beyond its original call. Cases are processed in fixed order, not by correctness. When the allowance runs out, unattempted cases keep their baseline answers and interrupted chains count as incomplete. Each run uses its full allowance. Total calls equal the shared baseline plus the additional calls across both tasks.

Standalone logical cost counts each policy as if run separately, including initial diagnosis and reused native responses. Caching can avoid a physical request without removing its logical cost. We also record input and output tokens. Call ceilings exclude tool computation and do not equate token counts or elapsed time.

\paragraph{Tool-inclusive timing.}
We measure whole-case MedGemma time on 15 fixed cases, five per supported task. Three repeats under two policies (always-tool and selective-tool) and two feature conditions (recomputed and reused) give 180 trials. Every model request is fresh. Timing includes initial diagnosis, later answers, gates, and, for recomputed features, segmentation, geometry, and mask creation. It excludes model loading and development warm-up. Recomputing features does not imply a cold model or operating-system cache. These measurements do not establish Qwen latency.

\subsection{Scoring and uncertainty}

Whole-chain completion requires every criterion-through-final answer to be correct, including refinement and repeated anatomy turns. The common initial diagnosis is excluded. Stopped or missing continuations receive no credit, and all cases remain in denominators. One frozen deterministic option parser scores all policies, including multi-letter answers. Counts refer to agreement with benchmark references.

A block groups the questions at one of four stages: criterion, anatomy, measurement, or decision. All answers in a block must be correct, regardless of errors in earlier blocks. Depth counts consecutive correct blocks from the start, from 0 to 4. These outcomes follow the benchmark framework.

Task-macro completion averages task rates equally, so it can differ from the fraction of all cases completed. Paired 95\% intervals resample patients with all their cases together. They describe sampling variation, not prior design exposure, and are unadjusted unless stated. Added analyses have separate families of seven supported-subset contrasts, six extension contrasts, and three measurement/representation contrasts. Each family has its own clustered resampling and multiplicity sensitivity, detailed below. None provides paper-wide error control.

The extension's primary contrast is selective minus always on the additional 146 cases. Final controls use final-answer correctness as the primary outcome in each oracle context set, and measurement correctness in the representation control. Selected strata and cross-model rankings are descriptive; we do not test a model-by-policy interaction.

\paragraph{Reproducibility.}
We use BF16, 1024-pixel inputs, and a 4,096-new-token limit. Decoding is deterministic except for voting and restart, which use temperature 0.7, top-$p$ 0.9, and request-specific seeds derived from 20261010. Broad MedGemma paired 95\% intervals use 10,000 patient-cluster bootstrap replicates with seed 20261010.

\paragraph{Saved-output check.}
We independently extract option letters from every saved native and fixed-evidence anatomy response on supported tasks. Agreement with the frozen parser checks whether zero block scores arise from extraction errors or the recorded answers. This computational check is not independent semantic or anatomical adjudication.

\paragraph{Data use.}
Use of CXReasonBench, its underlying PhysioNet data, and VinDr-CXR follows the applicable access agreements, research-use licences, and consent-related restrictions \citep{lee2025cxreasonbench,johnson2019mimic,nguyen2022vindr}. No new patient data were collected.

\section{Supporting Results}
\subsection{Matched-90 endpoints}
\begin{table*}[t]\centering\small
\begin{tabular}{llrrrrr}\toprule
Model & Task & Cases & Target correct & Correct continuation & Target to final & Whole chain\\\midrule
MedGemma & Inclusion & 30 & 5 $\to$ 13 & 4 $\to$ 5 & 2 $\to$ 5 & 2 $\to$ 5\\
MedGemma & Projection & 30 & 0 $\to$ 27 & 0 $\to$ 0 & 0 $\to$ 0 & 0 $\to$ 0\\
MedGemma & Cardiomegaly & 30 & 0 $\to$ 26 & 0 $\to$ 2 & 0 $\to$ 2 & 0 $\to$ 2\\
MedGemma & All & 90 & 5 $\to$ 66 & 4 $\to$ 7 & 2 $\to$ 7 & 2 $\to$ 7\\
Qwen & Inclusion & 30 & 4 $\to$ 17 & 12 $\to$ 10 & 0 $\to$ 10 & 0 $\to$ 6\\
Qwen & Projection & 30 & 6 $\to$ 28 & 0 $\to$ 0 & 0 $\to$ 0 & 0 $\to$ 0\\
Qwen & Cardiomegaly & 30 & 2 $\to$ 26 & 1 $\to$ 1 & 0 $\to$ 1 & 0 $\to$ 1\\
Qwen & All & 90 & 12 $\to$ 71 & 13 $\to$ 11 & 0 $\to$ 11 & 0 $\to$ 7\\
\bottomrule
\end{tabular}
\caption{Native $\to$ first-anatomy-intervention correctness counts on the matched panel, with 30 cases per task and 90 overall. Every column retains all cases. Continuation excludes the target; target-to-final includes it; whole chain additionally includes earlier evaluated answers but excludes the initial diagnosis. The two models share cases, not model-generated prefixes.}
\label{tab:matched90-endpoints}
\end{table*}
Table~\ref{tab:matched90-endpoints} separates all four correctness endpoints. The new MedGemma continuation contrast is +3.33 task-macro points, with exploratory 95\% interval [$-1.23$, 8.60]: four continuations become correct and one becomes incorrect. Five of 61 repaired targets have entirely correct continuations. The two originally complete chains remain complete. Of five new complete chains, four gain correct continuations and one preserves an already-correct continuation. There are no target harms. These observations do not establish an interaction between model and intervention.

The original Qwen paired matrix is retained below. Its 11 preserved correct continuations include seven newly complete chains and four with earlier errors; neither damaged continuation was originally complete.
\begin{table}[t]\centering\small
\begin{tabular}{lrr}\toprule
& \multicolumn{2}{c}{Intervention continuation}\\
Native continuation & Correct & Incorrect\\\midrule
Correct & 11 & 2\\
Incorrect & 0 & 77\\\bottomrule
\end{tabular}
\caption{Paired continuation correctness in the 90-case Qwen first-anatomy study. A correct continuation has every answer after the target correct; it excludes the target and earlier answers. Seven preserved correct continuations yield whole-chain completion after target repair; the remaining four retain earlier errors.}
\label{tab:qwen-continuations}
\end{table}

\subsection{Downstream stages and repaired-target strata}
\begin{table*}[t]\centering\small
\begin{tabular}{llrrrrr}\toprule
 & & & \multicolumn{2}{c}{MedGemma} & \multicolumn{2}{c}{Qwen}\\
Task & Block & Cases & Native $\to$ intervention & G / L & Native $\to$ intervention & G / L\\\midrule
All & All anatomy & 90 & 5 $\to$ 27 & 22 / 0 & 0 $\to$ 25 & 25 / 0\\
All & Remaining anatomy & 64 & 10 $\to$ 9 & 1 / 2 & 7 $\to$ 5 & 0 / 2\\
All & Measurement & 90 & 23 $\to$ 24 & 6 / 5 & 23 $\to$ 24 & 4 / 3\\
All & Final decision & 90 & 60 $\to$ 61 & 3 / 2 & 33 $\to$ 32 & 9 / 10\\
Inclusion & All anatomy & 30 & 5 $\to$ 13 & 8 / 0 & 0 $\to$ 13 & 13 / 0\\
Inclusion & Remaining anatomy & 17 & 7 $\to$ 7 & 0 / 0 & 5 $\to$ 5 & 0 / 0\\
Inclusion & Measurement & 30 & 15 $\to$ 16 & 3 / 2 & 19 $\to$ 17 & 0 / 2\\
Inclusion & Final decision & 30 & 14 $\to$ 14 & 1 / 1 & 17 $\to$ 16 & 1 / 2\\
Projection & All anatomy & 30 & 0 $\to$ 6 & 6 / 0 & 0 $\to$ 6 & 6 / 0\\
Projection & Remaining anatomy & 24 & 2 $\to$ 0 & 0 / 2 & 2 $\to$ 0 & 0 / 2\\
Projection & Measurement & 30 & 2 $\to$ 1 & 0 / 1 & 0 $\to$ 2 & 2 / 0\\
Projection & Final decision & 30 & 26 $\to$ 25 & 0 / 1 & 6 $\to$ 10 & 6 / 2\\
Cardiomegaly & All anatomy & 30 & 0 $\to$ 8 & 8 / 0 & 0 $\to$ 6 & 6 / 0\\
Cardiomegaly & Remaining anatomy & 23 & 1 $\to$ 2 & 1 / 0 & 0 $\to$ 0 & 0 / 0\\
Cardiomegaly & Measurement & 30 & 6 $\to$ 7 & 3 / 2 & 4 $\to$ 5 & 2 / 1\\
Cardiomegaly & Final decision & 30 & 20 $\to$ 22 & 2 / 0 & 10 $\to$ 6 & 2 / 6\\
\bottomrule
\end{tabular}
\caption{Post-review descriptive paired blocks from the original matched-90 single-answer traces, not full-policy trajectories. G/L denotes paired gains/losses. All anatomy includes the target; remaining anatomy excludes it. A block is correct only when all its applicable turns are correct. Cases lacking a later anatomy turn (13 Inclusion, six Projection, seven Cardiomegaly) are not applicable for that block, not counted as successes. Measurement and final outcomes retain all 30 cases per task. No new inference or inferential/model-interaction test is performed.}
\label{tab:matched90-stage-details}
\end{table*}
\begin{table*}[t]\centering\small
\begin{tabular}{llrrrr}\toprule
Model & Repaired target type & Cases & \shortstack{Correct continuation\\Native $\to$ intervention} & Gains / losses & \shortstack{First failure\\A / M / F}\\\midrule
MedGemma & Request only & 16 & 0 $\to$ 0 & 0 / 0 & 16 / 0 / 0\\
MedGemma & Request and selection & 25 & 0 $\to$ 0 & 0 / 0 & 23 / 2 / 0\\
MedGemma & Selection without request & 20 & 2 $\to$ 5 & 4 / 1 & 0 / 13 / 2\\
Qwen & Request only & 9 & 0 $\to$ 0 & 0 / 0 & 9 / 0 / 0\\
Qwen & Request and selection & 25 & 0 $\to$ 0 & 0 / 0 & 25 / 0 / 0\\
Qwen & Selection without request & 25 & 13 $\to$ 11 & 0 / 2 & 0 / 14 / 0\\
\bottomrule
\end{tabular}
\caption{Post-review request/selection strata partition the 61 MedGemma and 59 Qwen repaired targets in the matched-90 panel. A request selects an option containing ``Need new options''; mixed responses also select a candidate. The first two rows per model sum to 41 and 34 request-containing repairs. Native/intervention comparisons use the same cases within each outcome-selected stratum. A/M/F denote first subsequent failure at anatomy/measurement/final decision after intervention; successful continuations have no failure. Different remaining questions prevent a causal comparison of strata.}
\label{tab:matched90-request-strata}
\end{table*}
The task-level pairs in Table~\ref{tab:matched90-stage-details} show why a zero continuation score need not imply unchanged later answers. Qwen Projection has two measurement gains without losses and six final-decision gains against two losses, despite zero entirely correct continuations in both arms. Conversely, MedGemma Projection loses one measurement and one final decision without gains at either endpoint. Overall full-anatomy correctness rises from five to 27 for MedGemma and zero to 25 for Qwen; those gains include the directly repaired target and must not be relabelled downstream improvements.

MedGemma's 41 request-containing repairs comprise 21 Projection and 20 Cardiomegaly cases; its 20 no-request repairs comprise eight Inclusion, six Projection and six Cardiomegaly cases. Correct continuations among those no-request groups are respectively three, zero and two after intervention. Of the 41 requests, 39 next fail at anatomy and two at measurement. Qwen's corresponding request totals are 16 Projection and 18 Cardiomegaly; all 34 next fail at anatomy. Table~\ref{tab:matched90-request-strata} compares each selected subgroup with its own native outcomes, not the full-panel native denominator.

\subsection{Earlier MedGemma correction and continuation}
On 75 MedGemma Cardiomegaly cases, each tool policy corrects 58 initially wrong first-anatomy answers. Only two cases have every target-to-final answer correct, and these are also the only complete chains (Table~\ref{tab:refit-matched}). Target-to-final scoring excludes earlier answers, so prior errors alone cannot explain these failures. The conditional rate is 2/58 (3.4\%), not a completion rate over all 75 cases. The three tool policies correct the same cases.

Of the 58 corrected MedGemma answers, 43 include ``Need new options,'' including 16 request-only responses. None of these 43 has an entirely correct continuation. Every requested next panel, including reference candidates, is delivered along the predefined benchmark sequence. Missing delivery does not explain the failures. Among the 15 corrected selections without a request, two have correct continuations (13.3\%); the rest fail at measurement or decision. Most first failures overall occur at another anatomy question (Table~\ref{tab:carry-failures}).

Qwen shows the same distinction between requests and completed selections. All 34 corrected requests next fail at anatomy. Among 25 corrected targets requiring no further options, 11 have correct continuations and 14 first fail at measurement. Restricting this group to correct earlier evaluated prefixes leaves seven complete chains and seven measurement failures. These post-hoc strata distinguish unresolved anatomy from subsequent measurement failures. All 12 initially correct Qwen targets retain their full accepted histories. Exact replay also preserves 12 initially correct MedGemma Inclusion targets and their continuations.

\begin{table}[tbp]\centering\small
\begin{tabular}{lrrr}\toprule
Arm & Target & Target-to-final & Whole chain\\\midrule
\RefitMatchedRows\bottomrule\end{tabular}
\caption{Single-answer intervention on 75 Cardiomegaly cases, with earlier answers fixed and later questions answered by the model alone. Columns count cases with a correct target, a correct target and all later answers (target-to-final), or a correct whole chain including earlier evaluated answers but excluding the initial diagnosis.}
\label{tab:refit-matched}
\end{table}
\paragraph{Failure locations and earlier rules (post-hoc).}
Table~\ref{tab:carry-failures} retains the complete first-failure and request-type counts. Failure locations do not establish causes; the three policies correct the same cases and are not independent replications. Request-only cases first fail at later anatomy; mixed request/selection cases fail at anatomy or measurement. No-request failures include one measurement response without a parseable valid option. Different remaining questions prevent a causal interpretation of request-group rates. With a correct earlier diagnostic-rule answer, 7.4\% of repaired targets have correct continuations; with a wrong earlier rule, none does.
\begin{table}[tbp]\centering\small
\begin{tabular}{lr}\toprule
First failure or success & Cases /58\\\midrule
\CarryFailureRows\bottomrule\end{tabular}
\caption{First downstream failure among 58 corrected Cardiomegaly targets under selective-tool (post-hoc). Each branch contributes once. Stage rows contain incorrect legal selections; the single unparsed/illegal reply is at measurement. Successful branches have no downstream failure.}
\label{tab:carry-failures}
\end{table}

\subsection{Broad-cohort completion and prompt controls}
\begin{table*}[t]\centering\small

\begin{tabular}{lrrrrrr}\toprule
Arm & Inclusion & Projection & Cardiomegaly & Other nine & Total & Macro (\%)\\
Cases & 84 & 77 & 75 & 668 & 904 & \\\midrule
\RefitCompletionRows\midrule
\SelectedPromptCompletionRow
\CriterionOnlyCompletionRow\bottomrule\end{tabular}
\caption{MedGemma whole-chain completion on 904 cases from patients outside the development set. VLM + evidence uses the fixed prompt; the final two rows are follow-ups. Criterion-only selects criterion/refinement answers and uses native generation elsewhere. Other nine tasks lack visual adapters. Macro averages within-task completion (\%).}
\label{tab:refit-completion}
\end{table*}
\paragraph{Full-cohort completion.}
The MedGemma completion advantage over prompting remains when outcomes are aggregated over all twelve evaluation tasks. Selective-tool exceeds fixed evidence and native generation, with paired intervals excluding zero (Table~\ref{tab:refit-contrasts}). Even the best policy, however, completes fewer than one in twenty chains.

\paragraph{Prompt selection improves anatomy but not completion.}
Development prompt selection improves anatomy answers, especially for Inclusion, without increasing complete chains. It also produces one entirely correct anatomy block in each of Projection and Cardiomegaly, where fixed evidence produces none. Selective-tool retains a completion advantage over this selected prompt (Table~\ref{tab:refit-contrasts}).

\paragraph{Criterion correction rarely completes chains.}
Criterion-only makes every criterion block correct, while leaving most later anatomy blocks wrong. Its completion rate is close to native's; uncertainty permits either gains or losses. Always-tool outperforms criterion-only (Table~\ref{tab:criterion-contrasts}), but that broad-cohort comparison adds both anatomy selection and final checks. The supported-cohort ablation separates their contributions. Table~\ref{tab:refit-cost} gives request and token costs.

\paragraph{Querying first adds calls without an established advantage.}
Selective-tool uses nearly twice as many logical calls as always-tool (Table~\ref{tab:refit-cost}). The interval for selective minus always spans zero, establishing neither superiority nor equivalence (Table~\ref{tab:refit-contrasts}). The policies complete equal numbers of supported cases, but not the same cases. Selective-tool loses no complete chains relative to native; this does not rule out harm to individual correct answers.

\paragraph{Criterion agreement does not require image interpretation.}
Always-tool and selective-tool make every supported-task criterion block correct by matching option text to a protocol, without using the image. They increase consecutive correct stages, but the criterion-only control shows that correct rule answers need not produce complete chains. Native generation, conversely, often answers the final Projection question correctly despite earlier errors.

\paragraph{Zero anatomy blocks do not mean zero correct answers.}
In this MedGemma comparison, neither native nor fixed evidence completes an anatomy block on Projection or Cardiomegaly. Both answer some individual questions correctly, but neither gets the first anatomy target right. An independent extraction of option letters from all saved anatomy replies agrees with the frozen parser. Dropped correct selections therefore do not explain these zeros. A few responses use invalid labels.

Omitting a required candidate request is one recurring response pattern. Most Cardiomegaly first-target references include ``Need new options,'' but native selects it only once and fixed evidence never does. The audit does not determine whether image interpretation, instructions, or earlier answers cause the omission.

\paragraph{Tools-only is limited by coverage.}
Tools-only stops on all 904 cases because its gates cannot answer every question conclusively. Its zero completion reflects limited coverage as well as correctness.
\begin{table}[tbp]\centering\small
\begin{tabular}{lrrrr}\toprule
Comparison & $\Delta$ & 95\% interval & Gains & Losses\\\midrule
\shortstack[l]{Criterion only\\$-$ native} & 0.16 & [-0.56, 0.90] & 7 & 6\\
\shortstack[l]{Always tool\\$-$ criterion only} & 2.79 & [1.80, 3.83] & 28 & 1\\\bottomrule
\end{tabular}
\caption{Full-cohort criterion-only ablation. $\Delta$ is the task-macro completion difference in percentage points; intervals use paired patient-cluster resampling. Gains and losses count changes in whole-chain completion.}
\label{tab:criterion-contrasts}
\end{table}
\begin{table}[tbp]\centering\small
\begin{tabular}{lrrr}\toprule
Comparator & $\Delta$ & 95\% interval & G/L\\\midrule
\RefitContrastRows\midrule
\SelectedPromptContrastRow\bottomrule\end{tabular}
\caption{Selective-tool minus comparator: task-macro differences and paired patient-cluster 95\% intervals (percentage points). Gains/losses count cases that become complete or incomplete relative to the comparator.}
\label{tab:refit-contrasts}
\end{table}
\begin{table}[tbp]\centering\small
\begin{tabular}{lrrr}\toprule
Arm & Calls & Tokens (M) & Stopped\\\midrule
\RefitCostRows\midrule
\CriterionOnlyCostRow\bottomrule\end{tabular}
\caption{Standalone logical VLM costs on 904 cases, including the criterion-only follow-up. Calls include initial diagnosis and required queries/replays; tokens sum input and output (millions). Tool compute and pipeline latency are excluded.}
\label{tab:refit-cost}
\end{table}
\begin{table}[tbp]\centering\small
\begin{tabular}{lrrrrr}\toprule
Arm & C & A & M & D & Depth\\\midrule
\RefitStageRows\bottomrule\end{tabular}
\caption{MedGemma five-arm block correctness in the three supported tasks. C/A/M/D denote criterion (including refinement), complete anatomy block, measurement and decision. Depth credits the consecutive correct prefix (0--4). VLM + evidence uses the fixed prompt.}
\label{tab:refit-stages}
\end{table}

\subsection{Request budgets and measured time}
On the initial 90 Qwen cases, selective-tool completes 22 chains versus 13 for always-tool. On the additional 146, the order reverses numerically: 23 versus 27, or $-2.47$ task-macro points [$-7.04$, 2.08]. Across all 236 cases, completion is 45 versus 40 with 14 gains and nine losses: +2.37 points [$-1.47$, 6.25]. These intervals establish neither superiority nor equivalence. Both MedGemma policies complete 31/236 supported chains (13.1\% pooled); across 904 cases, selective minus always is $-0.43$ task-macro points [$-1.50$, 0.62]. These denominators and comparisons are distinct.

This control uses 161 Inclusion/Projection cases, a shared native baseline, and limited extra requests, rather than the unrestricted 904-case comparison. Outcomes reflect both the intervention and the allocation of calls.

Always-tool completes the most chains at every tested allowance (Table~\ref{tab:refit-budgets}). Its lead over selective-tool is largest at the tightest limit and narrows as calls become available. Using conclusive tool answers before querying leaves more calls for unsupported questions and later answers.

Retry, three-answer voting, restart, and evidence prompting do not close the gap. More calls need not yield more completed chains: an attempted intervention can damage a successful baseline or exhaust its allowance mid-sequence. The ranking applies to these allowances and the fixed case order.
\begin{table}[tbp]\centering\small
\begin{tabular}{lrrrr}\toprule
Arm & 33 & 45 & 60 & 90\\\midrule
\RefitBudgetRows\bottomrule\end{tabular}
\caption{Completed chains among the 161 Inclusion and Projection cases. Columns give the extra calls allowed for each task, beyond the shared baseline of 1,089 calls. Every new sample and later answer counts toward the allowance. Cases not attempted retain their baseline answers.}
\label{tab:refit-budgets}
\end{table}

\paragraph{Logical calls in Qwen.}
Across 236 Qwen cases, selective-tool uses 1,558 logical calls versus 710 for always-tool, a 2.19-fold ratio. The initial 90 cases contribute 598 versus 268 calls; the additional 146 contribute 960 versus 442. Extra calls do not establish a full-cohort completion advantage. This ratio is not a Qwen latency measurement.

\paragraph{Measured time includes tool computation.}
\begin{table}[tbp]\centering
{\small
\begin{tabular}{llrr}\toprule
Features & Policy & Median (s) & p90 (s)\\\midrule
Recomputed & Always & 12.92 & 38.15\\
Recomputed & Selective & 31.38 & 53.44\\
Reused & Always & 12.66 & 37.92\\
Reused & Selective & 31.22 & 53.38\\\bottomrule
\end{tabular}}
\caption{Tool-inclusive MedGemma case latency: 45 trials per cell, from 15 cases repeated three times. Model loading and warm-up are excluded; model requests are never response-cached.}
\label{tab:timing}
\end{table}
MedGemma timing favors always-tool with features either recomputed or reused (Table~\ref{tab:timing}). The ratio of median case times is about 2.4--2.5, not an average paired speedup. Each cell repeats 15 cases three times rather than measuring 45 independent patients. All 180 accepted histories match their frozen baseline, and no request reaches the token cap. No foreign GPU process is observed in 941 five-second samples, although transient interference cannot be excluded.

\section{Additional Protocol and Robustness Details}
The main text reports broad MedGemma results and the full supported-cohort comparison. Here we give initial balanced-subset controls, uncertainty sensitivities, replay checks, and conditional analyses. The 90-case first-anatomy-only intervention and 236-case criterion + anatomy policy are different interventions.
\begin{table*}[t]\centering
{\small
\begin{tabular}{lrrrr}
\toprule
& \multicolumn{2}{c}{Supported MedGemma ($n=236$)} & \multicolumn{2}{c}{Matched cases ($n=90$)}\\
Condition & Complete & Task-macro (\%) & MedGemma & Qwen\\\midrule
Native & 7 & 2.78 & 2 & 0\\
Criterion only & 4 & 1.59 & --- & ---\\
Criterion + anatomy & 23 & 9.50 & 11 & ---\\
Always tool & 31 & 12.77 & 13 & 13\\
Selective tool & 31 & 12.85 & 12 & 22\\
Fixed-system evidence & 6 & 2.38 & --- & ---\\
Corrected-system evidence & 9 & 3.57 & 2 & 5\\
First-anatomy only & --- & --- & --- & 7\\\bottomrule
\end{tabular}}
\caption{Whole-chain completion in the supported MedGemma cohort and the initial balanced model-matched subset (30 cases per task). Matched columns are raw counts, not percentages. Dashes denote conditions outside this displayed comparison, not zero scores. Criterion + anatomy and first-anatomy-only are different interventions. This table retains the original conditions; the later MedGemma first-anatomy-only extension appears separately in Table~\ref{tab:matched90-endpoints}.}
\label{tab:initial90-components}
\end{table*}
\begin{table*}[t]\centering
{\small
\setlength{\tabcolsep}{4pt}
\begin{tabular}{lrrrr}\toprule
Contrast & $\Delta$ & Primary 95\% & Bonferroni & Holm $p$\\\midrule
MedGemma: criterion + anatomy $-$ criterion only & 7.91 & [4.37, 11.71] & [3.12, 13.18] & 0.000275\\
MedGemma: always $-$ criterion + anatomy & 3.27 & [1.08, 5.93] & [0.42, 7.12] & 0.0352\\
MedGemma: corrected $-$ fixed evidence & 1.19 & [$-0.42$, 3.07] & [$-0.97$, 3.80] & 0.375\\
MedGemma: always $-$ corrected evidence & 9.19 & [5.68, 12.91] & [4.51, 14.39] & 0.0000134\\
Qwen: always $-$ native & 14.44 & [7.94, 21.46] & [5.72, 24.35] & 0.00122\\
Qwen: always $-$ corrected evidence & 8.89 & [3.42, 15.19] & [2.05, 17.80] & 0.0313\\
Qwen: selective $-$ always & 10.00 & [3.54, 16.67] & [1.15, 19.27] & 0.0352\\\bottomrule
\end{tabular}}
\caption{Primary intervals and post-results sensitivity across all seven specified supported-subset contrasts. Differences and intervals are task-macro percentage points. Primary 95\% intervals use 10,000 patient-cluster draws; supplementary Bonferroni intervals use 100,000. Sign-swap $p$-values require within-patient condition-label exchangeability. MedGemma contrasts use 236 cases; Qwen contrasts use the initial 90. Qwen extension results are reported separately in Table~\ref{tab:extension-sensitivity}.}
\label{tab:sensitivity}
\end{table*}
\begin{table*}[t]\centering
{\small
\begin{tabular}{lrrrr}\toprule
Qwen contrast & $\Delta$ & 95\% interval & Bonferroni interval & Gains/losses\\\midrule
\multicolumn{5}{l}{Additional 146 cases (105 patients)}\\
Selective $-$ always & $-2.47$ & [$-7.04$, 2.08] & [$-8.64$, 3.65] & 4/8\\
Always $-$ native & 16.94 & [11.18, 22.93] & [9.37, 25.10] & 26/0\\
Always $-$ corrected evidence & 13.24 & [7.73, 19.06] & [5.94, 21.22] & 21/1\\\midrule
\multicolumn{5}{l}{Full 236 cases (149 patients)}\\
Selective $-$ always & 2.37 & [$-1.47$, 6.25] & [$-2.78$, 7.58] & 14/9\\
Always $-$ native & 16.03 & [11.39, 20.87] & [9.83, 22.58] & 39/0\\
Always $-$ corrected evidence & 11.66 & [7.56, 15.91] & [6.21, 17.40] & 29/1\\\bottomrule
\end{tabular}}
\caption{Qwen extension contrasts specified before additional inference. Differences and intervals are task-macro percentage points. Both intervals use 100,000 patient-cluster draws (seed 20261113); Bonferroni per-contrast coverage is 99.1667\% across this separate six-comparison family. Gains/losses count whole-chain changes. The full 236 cases include the already-observed initial 90; this is not an untouched validation cohort.}
\label{tab:extension-sensitivity}
\end{table*}

\section{Full Supported-Cohort Model Comparison}
The full-cohort policy and component rows are consolidated in main Table~\ref{tab:policy-comparison}, including the fixed-system evidence condition. They are not repeated here. First-anatomy-only outcomes use the separate matched-90 panel in Table~\ref{tab:matched90-endpoints}.

\begin{table*}[t]\centering
{\small
\begin{tabular}{lrrrrrr}\toprule
& \multicolumn{2}{c}{Initial 90 cases} & \multicolumn{2}{c}{Additional 146 cases} & \multicolumn{2}{c}{Full 236 cases}\\
Condition & MedGemma & Qwen & MedGemma & Qwen & MedGemma & Qwen\\\midrule
Native & 2 & 0 & 5 & 1 & 7 & 1\\
Always tool & 13 & 13 & 18 & 27 & 31 & 40\\
Selective tool & 12 & 22 & 19 & 23 & 31 & 45\\
Corrected-system evidence & 2 & 5 & 7 & 7 & 9 & 12\\\bottomrule
\end{tabular}}
\caption{Correct whole chains under the four matched policies, retaining both case subsets and their union. The initial 90 cases contain 75 patients and the additional 146 contain 105; 31 patients appear in both, yielding 149 patients in the full cohort. Counts are not task-macro percentages. The subsets are not independent patient replications.}
\label{tab:partition-counts}
\end{table*}

Table~\ref{tab:partition-counts} separates the initial 90, additional 146, and full 236 cases for all four policies. The extension retains initial outputs and evaluates their exact ordered complement. It does not rank outcomes, refit thresholds, or change decoding. Before the additional run, six fresh Qwen requests reproduce saved responses and token counts. All 584 additional case-policy records are saved and independently replayed before local scoring. Rescoring the initial four-policy records reproduces their frozen outcomes exactly.

The primary extension contrast is selective minus always on the additional 146 cases. The full-cohort contrast includes the already-observed initial subset. Three contrasts on each partition form a separate six-comparison family (Table~\ref{tab:extension-sensitivity}). Unadjusted 95\% and Bonferroni percentile intervals use 100,000 patient-cluster draws (seed 20261113), with Bonferroni per-contrast coverage of 99.1667\%. Additional and full cohorts contain 105 and 149 patient clusters. The extension follows the initial results and is not independent confirmation. Neither this family nor the separate seven-contrast analysis in Table~\ref{tab:sensitivity} provides paper-wide error control.

\section{Post-Results Robustness and Propagation Analyses}
These analyses use frozen scores and saved outputs, without new inference or changed exclusions. They are post-results analyses, not additional preregistered experiments.

\paragraph{Multiplicity and sparse outcomes.}
For the same seven primary supported-subset contrasts, 100,000 patient-cluster bootstrap draws (seed 20261111) give Bonferroni per-contrast coverage of 99.2857\%. The first 10,000 draws reproduce the primary intervals. Percentile-bootstrap coverage is approximate, not a guarantee of exact small-sample familywise control.

Exact patient-block sign swaps exchange condition labels jointly across a patient's cases and use a task-macro statistic. Holm adjustment covers all seven comparisons. Exactness requires within-patient label exchangeability: swapping the two labels must be valid under the null. Patients were not randomly assigned to clinical treatments; exchangeability is an additional assumption. Neither sensitivity corrects benchmark exposure, scoring errors, or proxy validity.

\paragraph{Qwen propagation strata (90 cases).}
Among 59 corrected first-anatomy targets, seven have correct earlier prefixes and continuations; four retain an earlier error but have correct continuations; 12 have only later errors; and 36 have both earlier and later errors. All 48 unsuccessful continuations fail immediately after the target: 34 at anatomy and 14 at measurement. The 34 additional-options cases comprise 16 Projection and 18 Cardiomegaly cases.

Among the 25 corrected targets requiring no further options, correct continuations occur in 10/13 Inclusion, 0/6 Projection, and 1/6 Cardiomegaly cases. Within this group, restricting to an entirely correct earlier evaluated prefix, Inclusion has six correct continuations among eight cases and Cardiomegaly one among six. No Projection case qualifies. Initial diagnosis is excluded from prefix correctness, as from chain completion. All 13 correct native continuations occur among the 25 corrected targets requiring no further options. Eleven remain correct; two Inclusion continuations become incorrect. No previously incorrect continuation becomes entirely correct.

\paragraph{Qwen policy discordance (initial 90 cases).}
Eleven initial cases have different whole-chain outcomes under selective-tool and always-tool. Nine selective gains and the one loss are Cardiomegaly cases; the remaining gain is Inclusion. Before measurement, both policies have identical parsed choices, questions, and image inputs. Criterion wording differs in all 11 pairs; anatomy wording also differs in one. The losing condition first fails at measurement. Both policies have identical anatomy-block counts in this subset.

This outcome-selected comparison motivates the fixed-choice representation control below. Neither analysis establishes the mechanism of policy differences in the additional 146 cases or pooled 236 cases.

\paragraph{Request quality and timing checks.}
Supported MedGemma additions use 1,438 fresh evaluation requests. Seven hit the token cap in three retained corrected-evidence cases. Qwen's initial 90-case five-arm study uses 1,748 fresh requests, with no cap hits and at most 315 output tokens. Its four-arm extension adds 2,588 fresh requests, also without cap hits, with at most 345 output tokens. The six reproduction requests are separate. Full histories contain up to 21 images for either model. Neither always-tool nor selective-tool directly selects a measurement answer in either Qwen subset.

Each timing cell has 45 trials and uses 129 logical calls for always-tool or 303 for selective-tool. All 180 accepted histories reproduce the frozen parent policies. Reusing features does not reuse model responses.

\section{Exploratory Stage-Transition Audit}
\begin{table*}[t]\centering\small
\begin{tabular}{llrrrrr}\toprule
Model & Stage & Turns & W$\to$C & C$\to$W & C$\to$C & W$\to$W\\\midrule
MedGemma & Criterion/refinement & 451 & 256 & 0 & 195 & 0 \\
MedGemma & Anatomy & 399 & 231 & 0 & 33 & 135 \\
MedGemma & Measurement & 236 & 0 & 0 & 55 & 181 \\
MedGemma & Final decision & 236 & 47 & 29 & 143 & 17 \\
Qwen & Criterion/refinement & 451 & 144 & 0 & 307 & 0 \\
Qwen & Anatomy & 399 & 223 & 0 & 64 & 112 \\
Qwen & Measurement & 236 & 0 & 0 & 76 & 160 \\
Qwen & Final decision & 236 & 68 & 6 & 103 & 59 \\
\bottomrule\end{tabular}
\caption{Same-turn queried-versus-accepted correctness under selective-tool on all 236 cases per model. Each pair has an identical preceding accepted history. C means frozen scorer = 1; W includes every other score, including unparsed/IDK/N/A. Refinements and repeated anatomy turns are retained, so counts are not independent patients. C$\to$C denotes retained correctness, not necessarily unchanged text. Measurement gates make no direct replacements. These are not native-policy versus selective-policy trajectories or independent anatomical judgments.}
\label{tab:stage-transitions}
\end{table*}

The audit compares queried and accepted selective-tool responses on 236 cases under the same preceding history: 1,322 turns per model, 2,644 pairs total. Checks cover original requests, questions, image sequences, and history hashes. Shared native requests qualify only when their complete contexts match. Pass-through actions retain identical text. A correct-to-correct transition means correctness is retained; an unchanged correct response additionally requires text equality. All non-correct scores, including IDK, N/A, and unparsed responses, remain included.

Always-tool has no model response at conclusive gates, so we do not impute a pre-gate answer. Separate paired trajectory analyses compare native, always-tool, selective-tool, and corrected evidence by turn, stage block, and chain. Because earlier histories can differ, these are policy comparisons, not isolated causal stage effects. Whole-chain selective-minus-always changes comprise ten gains and ten losses for MedGemma, and 14 gains and nine losses for Qwen. The stage audit is descriptive, not a fitted regression. Repeated turns are not independent patients.

\paragraph{Final-rule construction versus empirical harms.}
The 29 harmful MedGemma final replacements occur in 13 Inclusion, eight Projection and eight Cardiomegaly cases. A post-review audit reconstructs each original selective-tool history, verifies the same-context queried and accepted answers and the wrong accepted measurement, and reproduces the saved conclusive gate selection. Replacing only the accepted measurement with its benchmark-reference option makes the same deterministic gate select the reference final answer in all 29 cases, with no indeterminate or inconsistent cases. A separate direct invocation of the rule reproduces those checks. This is rule replay, not a model-generation oracle experiment or clinical validation. It verifies the compatibility condition in these actual MedGemma histories rather than importing it from the separate Qwen oracle contexts. Thus the association with wrong measurements is expected from the rule; the empirical evidence is the count and direction of replacements.

\section{Oracle Measurement and Accepted-Answer Representation Controls}
\begin{table*}[t]\centering\small
\begin{tabular}{llrrrr}\toprule
Context & Representation & M & D & Suffix & Chain\\\midrule
Native236 & Original measurement & 61 & 88 & 88 & 1 \\
Native236 & Canonical native & 61 & 94 & 94 & 1 \\
Native236 & Canonical oracle & 236 & 127 & 127 & 1 \\
\midrule
Anatomy90 & Original measurement & 24 & 32 & 32 & 7 \\
Anatomy90 & Canonical native & 24 & 28 & 28 & 5 \\
Anatomy90 & Canonical oracle & 90 & 41 & 41 & 7 \\
\midrule
Selective-prefix236 & Original & 76 & 109 & 40 & 36 \\
Selective-prefix236 & Canonical criterion & 73 & 110 & 37 & 33 \\
\bottomrule\end{tabular}
\caption{Qwen prefix controls: numbers of correct measurement (M), final-decision (D), regenerated-suffix correctness and whole-chain completion. Native236 and Anatomy90 have 236 and 90 contexts and overlap; they are not pooled. Oracle M is correct by construction. Its regenerated suffix contains only D, whereas the wording suffix contains M and D. Chains include fixed earlier evaluated answers but exclude the initial diagnosis. Both wording continuations are ungated; their baseline is not the full selective-policy outcome.}
\label{tab:prefix-outcomes}
\end{table*}
\begin{table*}[t]\centering\small
\begin{tabular}{llrllr}\toprule
Contrast versus original & Endpoint & $\Delta$ & 95\% interval & Bonferroni interval & G/L\\\midrule
Oracle / native236 & Final & 17.20 & [10.75, 23.58] & [9.31, 24.99] & 71/32 \\
Oracle / anatomy90 & Final & 10.00 & [-1.21, 20.85] & [-3.69, 23.24] & 20/11 \\
Criterion normalization & Measurement & -1.57 & [-5.77, 2.63] & [-6.75, 3.54] & 13/16 \\
\bottomrule\end{tabular}
\caption{Three primary exploratory prefix-control contrasts. Differences and intervals are task-macro percentage points. Intervals use 100,000 patient-cluster draws (seed 20261114); the separate three-contrast Bonferroni sensitivity has 98.3333\% per-contrast coverage, with approximate bootstrap coverage and no paper-wide error control. Gains/losses (G/L) are paired changes in the specified endpoint, not necessarily whole chains.}
\label{tab:prefix-sensitivity}
\end{table*}
\begin{table*}[t]\centering\small
\begin{tabular}{lrrrrrr}\toprule
Context / stratum & $n$ & Orig. D & Norm. D & Oracle D & Orig./oracle chain & Chain G/L\\\midrule
Native: normalizable & 205 & 80 & 86 & 103 & 1/1 & 0/0 \\
Anatomy: normalizable & 66 & 29 & 25 & 33 & 7/7 & 2/2 \\
Anatomy: corrected, no request & 25 & 16 & 11 & 15 & 7/7 & 2/2 \\
Anatomy: measurement-first failure & 14 & 5 & 2 & 6 & 0/2 & 2/0 \\
Anatomy: correct prior prefix & 14 & 9 & 6 & 7 & 7/7 & 2/2 \\
\bottomrule\end{tabular}
\caption{Descriptive oracle strata. D is final-decision correctness; Norm. retains the native measurement choice in canonical form where both parsers agree. Chain G/L compares oracle with original. The last three rows are overlapping Anatomy90 strata, not independent cohorts; the two 14-case groups have different definitions. Correct prior prefix requires every evaluated answer before measurement to be correct, excluding the initial diagnosis. The 25/14 corrected-target strata were identified from earlier outcomes.}
\label{tab:prefix-secondary}
\end{table*}
These exploratory controls follow earlier benchmark results. Contexts, transformations, and analyses are fixed before new inference; positive, null, and adverse results are retained. They use the parent Qwen snapshot, BF16 precision, system instruction, deterministic decoding, complete image--text histories, and 4,096-token cap.

\paragraph{Oracle construction and controls.}
The 236 native and 90 first-anatomy-only histories give 326 contexts. Cases can occur in both sets, which are not independent samples. Each measurement response is retained, normalized with its parsed choice preserved, or replaced with the reference measurement option. Only the final decision is regenerated, with no downstream gate.

Canonical responses use \texttt{FINAL ANSWER: (letter) option text}, listing multiple options in sorted order when needed. No final-answer reference, reference explanation, or future answer is supplied. Oracle prefixes are explicitly reference-conditioned, not label-blind. Complete evaluation-reference tables remain separate from inference, and scoring uses the frozen local scorer.

Normalization requires both parsers to agree on a legal, nonempty option set and canonical rendering to preserve it. Otherwise, the original response is retained and flagged. This occurs in 31/236 native and 24/90 anatomy-intervention contexts. All stay in the primary original-versus-oracle analysis; only the common-format contrast is restricted to the 205 and 66 qualifying contexts. In these groups, normalized-native to oracle replacement produces 32 final-answer gains and 15 losses for native histories, and 12 gains and four losses for anatomy-intervention histories. An interval spanning zero does not establish equivalence.

\paragraph{Earlier errors limit completion; equal totals can hide changes.}
Only one native history has every evaluated premeasurement answer correct, and its chain is already complete. Unchanged completion of one is therefore structurally constrained; alone, it does not show that the model cannot use a correct measurement. Fourteen anatomy-intervention histories have entirely correct premeasurement answers; seven produce correct oracle final decisions. The fixed, unscored initial diagnosis can still affect continuation.

The anatomy-intervention total of seven complete chains hides two gains and two losses. Canonical-native normalization alone reduces completion from seven to five. The oracle restores the aggregate count to seven, not necessarily the same successful cases.

Two diagnostic groups come from earlier outcomes: the 25 corrected targets requiring no further options, and the 14 within that group whose first failure is measurement. In the latter group, original, canonical-native, and oracle contexts yield five, two, and six correct final decisions. Oracle chain completion rises from zero to two. These are not independent headline cohorts.

A separate fixed-rule check asks whether the benchmark measurement implies the final reference answer. It gives a determinate answer for 199/236 native and 71/90 anatomy-intervention contexts, with no disagreements. The other contexts are indeterminate, not excluded.

\paragraph{Criterion representation control.}
For 236 selective-tool histories, the premeasurement prefix is fixed except for criterion/refinement response text. Normalization preserves every parsed choice under both parsers, as well as initial and anatomy answers, questions, and image bytes and order. Measurement and final decision are generated natively without gates in both conditions. The baseline therefore uses the queried final response, not the accepted selective-policy answer.

Normalization changes 169 prefixes; all 67 unchanged prefixes remain included. No criterion response fails the dual-parser check. Normalization can remove explanations, so matching options does not mean that the full responses convey the same information. This intervention neither tests wording's effect on anatomy generation nor explains the entire policy ranking. Final correctness has 21 gains and 20 losses; completion has nine gains and 12 losses.

\paragraph{Uncertainty, replay, and scope.}
The two oracle final-correctness contrasts and the representation measurement-correctness contrast form a separate three-comparison family (Table~\ref{tab:prefix-sensitivity}). Patient-cluster intervals use 100,000 draws (seed 20261114), with unadjusted 95\% and approximate Bonferroni per-contrast coverage of 98.3333\%. Only the primary oracle contrast on 236 native histories excludes zero under this sensitivity. Secondary normalization and prefix-correctness strata are descriptive. Overlapping contexts are never pooled as independent samples, and benchmark exposure remains a limitation.

Six fresh reproduction requests match saved responses and token counts. All 1,450 planned trace records, representing 1,922 logical suffix calls, pass independent request/history replay. All 562 original baseline contexts reuse exact saved requests. The controls require 689 fresh evaluation requests, with no generation-cap hits and at most 339 output tokens. Computational replay and parser agreement do not supply independent anatomical or semantic judgments.

\clearpage
\section{Whole-Anatomy Reference Control}
\subsection{Paired outcomes}
\label{sec:whole-anatomy-results}
Tables~\ref{tab:anatomy-oracle-measurement} and~\ref{tab:anatomy-oracle-final} retain all pooled transitions, including wrong-to-wrong pairs, and nominal intervals for all three contrasts. The main text reports the two-primary measurement sensitivity separately; neither analysis establishes equivalence or a model ranking.

\begin{table*}[t]\centering\small
\begin{tabular}{llrrrrrrl}\toprule
Model & Contrast & $n$ & Correct: before $\to$ after & C$\to$C & C$\to$W & W$\to$C & W$\to$W & $\Delta$ macro [95\% CI]\\\midrule
MedGemma & C--B & 90 & 21 $\to$ 21 & 14 & 7 & 7 & 62 & $+0.00\ [-8.15, 8.10]$\\
MedGemma & C--A & 90 & 23 $\to$ 21 & 12 & 11 & 9 & 58 & $-2.22\ [-11.95, 7.64]$\\
MedGemma & B--A & 90 & 23 $\to$ 21 & 16 & 7 & 5 & 62 & $-2.22\ [-9.71, 5.38]$\\
Qwen & C--B & 90 & 23 $\to$ 28 & 21 & 2 & 7 & 60 & $+5.56\ [-0.76, 12.29]$\\
Qwen & C--A & 90 & 23 $\to$ 28 & 20 & 3 & 8 & 59 & $+5.56\ [-1.54, 12.98]$\\
Qwen & B--A & 90 & 23 $\to$ 23 & 16 & 7 & 7 & 60 & $+0.00\ [-8.28, 8.30]$\\
\bottomrule\end{tabular}
\caption{Measurement-block outcomes on the fixed 90-case/75-patient panel per model. A: saved native; B: canonical-native anatomy replay; C: whole reference-anatomy oracle. Contrasts are after minus before. Counts are pooled; differences equally weight tasks, in percentage points. Patient-cluster percentile intervals use 100,000 draws. C/W means correct/wrong at this endpoint, not whole-chain completion. All final-decision contrasts and secondary measurement contrasts are exploratory. Primary C--B contrasts form one two-model family; Bonferroni 97.5\% intervals are MedGemma [-9.33, 9.34], Qwen [-1.52, 13.38].}
\label{tab:anatomy-oracle-measurement}\end{table*}

\begin{table*}[t]\centering\small
\begin{tabular}{llrrrrrrl}\toprule
Model & Contrast & $n$ & Correct: before $\to$ after & C$\to$C & C$\to$W & W$\to$C & W$\to$W & $\Delta$ macro [95\% CI]\\\midrule
MedGemma & C--B & 90 & 67 $\to$ 64 & 59 & 8 & 5 & 18 & $-3.33\ [-11.19, 4.51]$\\
MedGemma & C--A & 90 & 60 $\to$ 64 & 55 & 5 & 9 & 21 & $+4.44\ [-3.60, 12.61]$\\
MedGemma & B--A & 90 & 60 $\to$ 67 & 57 & 3 & 10 & 20 & $+7.78\ [0.00, 15.56]$\\
Qwen & C--B & 90 & 32 $\to$ 41 & 27 & 5 & 14 & 44 & $+10.00\ [0.46, 19.80]$\\
Qwen & C--A & 90 & 33 $\to$ 41 & 22 & 11 & 19 & 38 & $+8.89\ [-3.28, 21.12]$\\
Qwen & B--A & 90 & 33 $\to$ 32 & 20 & 13 & 12 & 45 & $-1.11\ [-12.63, 10.17]$\\
\bottomrule\end{tabular}
\caption{Final-decision outcomes on the fixed 90-case/75-patient panel per model. A: saved native; B: canonical-native anatomy replay; C: whole reference-anatomy oracle. Contrasts are after minus before. Counts are pooled; differences equally weight tasks, in percentage points. Patient-cluster percentile intervals use 100,000 draws. C/W means correct/wrong at this endpoint, not whole-chain completion. All final-decision contrasts and secondary measurement contrasts are exploratory.}
\label{tab:anatomy-oracle-final}\end{table*}

\paragraph{Interpretation of the paired tables.}
A and B are not interchangeable even when totals tie: canonicalization preserves choices but may remove explanations. Final-decision contrasts are secondary, and the changed anatomy and generated measurement are jointly visible, so their effects do not identify measurement mediation. These anatomy-answer interventions remain separate from the earlier measurement-answer oracle; coinciding final totals do not make the histories or hypotheses replications.

\begin{table*}[t]\centering\small
\begin{tabular}{lllrrrrrr}\toprule
Model & Task & Contrast & Cases / patients & Correct: before $\to$ after & C$\to$C & C$\to$W & W$\to$C & W$\to$W\\\midrule
MedGemma & Inclusion & C--B & 30 / 30 & 13 $\to$ 14 & 9 & 4 & 5 & 12\\
MedGemma & Projection & C--B & 30 / 30 & 0 $\to$ 1 & 0 & 0 & 1 & 29\\
MedGemma & Cardiomegaly & C--B & 30 / 30 & 8 $\to$ 6 & 5 & 3 & 1 & 21\\
MedGemma & Inclusion & C--A & 30 / 30 & 15 $\to$ 14 & 9 & 6 & 5 & 10\\
MedGemma & Projection & C--A & 30 / 30 & 2 $\to$ 1 & 1 & 1 & 0 & 28\\
MedGemma & Cardiomegaly & C--A & 30 / 30 & 6 $\to$ 6 & 2 & 4 & 4 & 20\\
MedGemma & Inclusion & B--A & 30 / 30 & 15 $\to$ 13 & 12 & 3 & 1 & 14\\
MedGemma & Projection & B--A & 30 / 30 & 2 $\to$ 0 & 0 & 2 & 0 & 28\\
MedGemma & Cardiomegaly & B--A & 30 / 30 & 6 $\to$ 8 & 4 & 2 & 4 & 20\\
Qwen & Inclusion & C--B & 30 / 30 & 17 $\to$ 19 & 17 & 0 & 2 & 11\\
Qwen & Projection & C--B & 30 / 30 & 1 $\to$ 2 & 1 & 0 & 1 & 28\\
Qwen & Cardiomegaly & C--B & 30 / 30 & 5 $\to$ 7 & 3 & 2 & 4 & 21\\
Qwen & Inclusion & C--A & 30 / 30 & 19 $\to$ 19 & 17 & 2 & 2 & 9\\
Qwen & Projection & C--A & 30 / 30 & 0 $\to$ 2 & 0 & 0 & 2 & 28\\
Qwen & Cardiomegaly & C--A & 30 / 30 & 4 $\to$ 7 & 3 & 1 & 4 & 22\\
Qwen & Inclusion & B--A & 30 / 30 & 19 $\to$ 17 & 15 & 4 & 2 & 9\\
Qwen & Projection & B--A & 30 / 30 & 0 $\to$ 1 & 0 & 0 & 1 & 29\\
Qwen & Cardiomegaly & B--A & 30 / 30 & 4 $\to$ 5 & 1 & 3 & 4 & 22\\
\bottomrule\end{tabular}\caption{Descriptive task-level measurement pairs. A: saved native; B: canonical-native anatomy; C: whole reference-anatomy oracle. All 30 cases per task are retained. Patient counts overlap between tasks. No task-wise significance or causal subgroup comparison is claimed.}\label{tab:anatomy-oracle-measurement-tasks}\end{table*}

\begin{table*}[t]\centering\small
\begin{tabular}{lllrrrrrr}\toprule
Model & Task & Contrast & Cases / patients & Correct: before $\to$ after & C$\to$C & C$\to$W & W$\to$C & W$\to$W\\\midrule
MedGemma & Inclusion & C--B & 30 / 30 & 19 $\to$ 16 & 12 & 7 & 4 & 7\\
MedGemma & Projection & C--B & 30 / 30 & 26 $\to$ 26 & 26 & 0 & 0 & 4\\
MedGemma & Cardiomegaly & C--B & 30 / 30 & 22 $\to$ 22 & 21 & 1 & 1 & 7\\
MedGemma & Inclusion & C--A & 30 / 30 & 14 $\to$ 16 & 10 & 4 & 6 & 10\\
MedGemma & Projection & C--A & 30 / 30 & 26 $\to$ 26 & 26 & 0 & 0 & 4\\
MedGemma & Cardiomegaly & C--A & 30 / 30 & 20 $\to$ 22 & 19 & 1 & 3 & 7\\
MedGemma & Inclusion & B--A & 30 / 30 & 14 $\to$ 19 & 12 & 2 & 7 & 9\\
MedGemma & Projection & B--A & 30 / 30 & 26 $\to$ 26 & 26 & 0 & 0 & 4\\
MedGemma & Cardiomegaly & B--A & 30 / 30 & 20 $\to$ 22 & 19 & 1 & 3 & 7\\
Qwen & Inclusion & C--B & 30 / 30 & 16 $\to$ 18 & 16 & 0 & 2 & 12\\
Qwen & Projection & C--B & 30 / 30 & 7 $\to$ 11 & 3 & 4 & 8 & 15\\
Qwen & Cardiomegaly & C--B & 30 / 30 & 9 $\to$ 12 & 8 & 1 & 4 & 17\\
Qwen & Inclusion & C--A & 30 / 30 & 17 $\to$ 18 & 14 & 3 & 4 & 9\\
Qwen & Projection & C--A & 30 / 30 & 6 $\to$ 11 & 2 & 4 & 9 & 15\\
Qwen & Cardiomegaly & C--A & 30 / 30 & 10 $\to$ 12 & 6 & 4 & 6 & 14\\
Qwen & Inclusion & B--A & 30 / 30 & 17 $\to$ 16 & 13 & 4 & 3 & 10\\
Qwen & Projection & B--A & 30 / 30 & 6 $\to$ 7 & 0 & 6 & 7 & 17\\
Qwen & Cardiomegaly & B--A & 30 / 30 & 10 $\to$ 9 & 7 & 3 & 2 & 18\\
\bottomrule\end{tabular}\caption{Descriptive task-level final pairs. A: saved native; B: canonical-native anatomy; C: whole reference-anatomy oracle. All 30 cases per task are retained. Patient counts overlap between tasks. No task-wise significance or causal subgroup comparison is claimed.}\label{tab:anatomy-oracle-final-tasks}\end{table*}

\paragraph{Task and history strata.}
Each task has 30 cases from 30 patients, with overlap between tasks. Under C, measurement counts are 14/1/6 for MedGemma and 19/2/7 for Qwen across Inclusion/Projection/Cardiomegaly. Remaining benchmark-scoring failures are not independently established semantic or clinical errors. Task-wise differences are descriptive, without significance tests.

Table~\ref{tab:whole-anatomy-strata} distinguishes entire native-anatomy correctness from first-target correctness. Only five MedGemma native anatomy blocks are entirely correct; B and C are identical there by construction, so their zero discordance is not an independent robustness finding. Qwen has no such cases and no estimate for that empty stratum. Earlier criterion/refinement blocks are correct in 28 MedGemma and 30 Qwen cases; initial diagnosis remains unscored and may still be contradictory.

Native request-containing histories occur in one MedGemma and 24 Qwen cases; reference graphs contain requests in 64 cases per model. These are not the first-target repaired subgroups of 41/61 MedGemma and 34/59 Qwen. The strata answer different questions and are not causal comparisons of requesting behavior.

\begin{table*}[t]\centering\small
\begin{tabular}{lllrrrrrr}\toprule
Model & Saved-history stratum & Value & Cases & Patients & B correct & C correct & Gains & Losses\\\midrule
MedGemma & Native anatomy correct & No & 85 & 71 & 18 & 18 & 7 & 7\\
MedGemma & Native anatomy correct & Yes & 5 & 5 & 3 & 3 & 0 & 0\\
MedGemma & Earlier criteria correct & No & 62 & 54 & 13 & 12 & 3 & 4\\
MedGemma & Earlier criteria correct & Yes & 28 & 27 & 8 & 9 & 4 & 3\\
MedGemma & Native request & No & 89 & 75 & 20 & 20 & 7 & 7\\
MedGemma & Native request & Yes & 1 & 1 & 1 & 1 & 0 & 0\\
MedGemma & Reference request & No & 26 & 25 & 8 & 10 & 5 & 3\\
MedGemma & Reference request & Yes & 64 & 59 & 13 & 11 & 2 & 4\\
Qwen & Native anatomy correct & No & 90 & 75 & 23 & 28 & 7 & 2\\
Qwen & Native anatomy correct & Yes & 0 & 0 & --- & --- & --- & ---\\
Qwen & Earlier criteria correct & No & 60 & 51 & 10 & 13 & 3 & 0\\
Qwen & Earlier criteria correct & Yes & 30 & 29 & 13 & 15 & 4 & 2\\
Qwen & Native request & No & 66 & 53 & 18 & 22 & 6 & 2\\
Qwen & Native request & Yes & 24 & 24 & 5 & 6 & 1 & 0\\
Qwen & Reference request & No & 26 & 25 & 10 & 11 & 3 & 2\\
Qwen & Reference request & Yes & 64 & 59 & 13 & 17 & 4 & 0\\
\bottomrule\end{tabular}
\caption{Descriptive whole-anatomy C--B measurement pairs. Native anatomy means the entire block; earlier criteria include refinements and exclude initial diagnosis. Request flags concern selected request options, not their availability in the question. Groups overlap across rows and differ between models; these are not causal subgroup comparisons. The empty Qwen correct-anatomy stratum has no estimate.}
\label{tab:whole-anatomy-strata}\end{table*}

\paragraph{Parsing, caps, and coverage.}
Table~\ref{tab:whole-anatomy-quality} counts response-level flags with 90 answers per endpoint/model/condition. No selected option means an empty tuple after the frozen scorer's letter/option-text parsing; it scores incorrect but is not a human judgment that the answer is semantically wrong. Outside-vocabulary selections are separate parser diagnostics. No parser is changed after observing these outcomes, and no response is dropped or selectively regenerated.

The saved MedGemma A histories include one capped measurement from earlier native generation. The new study generates one capped MedGemma B final response; neither B nor C generates a capped measurement, and Qwen has no suffix cap hits in A/B/C. Both capped answers remain included in their original conditions. The maximum newly generated lengths are 4,096 tokens for MedGemma and 305 for Qwen. All conditions have complete endpoint coverage, with zero missing outputs or early-stopped trajectories; this is not a claim that every response reached a natural stopping token.

\begin{table*}[t]\centering\small
\begin{tabular}{llrrrrrr}\toprule
 & & \multicolumn{2}{c}{No selected option} & \multicolumn{2}{c}{Outside vocabulary} & \multicolumn{2}{c}{Token cap}\\
Model & Condition & Measurement & Final & Measurement & Final & Measurement & Final\\\midrule
MedGemma & A & 17 & 0 & 0 & 2 & 1 & 0\\
MedGemma & B & 13 & 0 & 0 & 2 & 0 & 1\\
MedGemma & C & 6 & 0 & 0 & 0 & 0 & 0\\
Qwen & A & 10 & 33 & 0 & 0 & 0 & 0\\
Qwen & B & 25 & 32 & 0 & 1 & 0 & 0\\
Qwen & C & 8 & 25 & 0 & 0 & 0 & 0\\
\bottomrule\end{tabular}
\caption{Response-level flags for the anatomy study, with 90 answers per endpoint/model/condition. A is saved native, B canonical-native, C the anatomy oracle. The MedGemma A measurement cap is inherited from saved native generation; the B final cap is newly generated. No response is excluded. No selected option means an empty tuple under the frozen letter/option-text scorer; outside-vocabulary selections are separate flags, not independently adjudicated semantic errors. All conditions have zero missing outputs and early-stopped trajectories.}
\label{tab:whole-anatomy-quality}\end{table*}

\subsection{Supplementary diagnostic review of unparsed final responses}
\label{sec:parser-audit}
An AI agent reviewed the complete current question, displayed options and complete response for the 25 Qwen C final responses with no selected option under the frozen scorer. Before inspecting individual cases, a written rubric distinguished (i) an explicit unambiguous answer missed by parsing, (ii) an ambiguous or contradictory answer, (iii) refusal or uncertainty, (iv) no answer to the requested decision, and (v) invalid labels or other unrecoverable selection formatting. Choices were to be recorded only when expressed unambiguously, without forcing a selection from context or a reference.

The review packet used shuffled neutral IDs Q001--Q025 and omitted condition fields, reference answers, correctness scores and patient/case identifiers. However, the reviewer knew that the subset comprised oracle parser failures: this was field masking, \emph{not condition-blinded review}. No reference answers were consulted for classification. Classifications were hash-sealed before the separate experimental verification accessed reference labels. The reviewer was an AI agent, not an independent human, radiologist or clinician.

All 25 responses supplied the requested ratio field but omitted the requested decision: 17 Projection responses gave right/left values without PA/AP, and eight Cardiomegaly responses gave a CTR without Yes/No. Thus all were category (iv), specifically \emph{partial numeric answers with the decision omitted}; none was categorized as an explicit answer missed by the parser, an ambiguous assertion, a refusal, or an invalid option label. For example, a Projection response was \texttt{Value: Right - 0.25, Left - 0.23}; a Cardiomegaly response was \texttt{Value: 0.55}. These are complete responses, not truncated excerpts. Deriving a choice from a ratio would add rule application rather than recover an expressed decision. Intended choices and ratio correctness remain unassessed.

This diagnostic review does not show that the underlying medical reasoning is wrong or that a different prompt would succeed. It changes no primary score, retains all 90 cases, and supplies no selectively corrected accuracy or paired contrast. Applying the same rubric to all responses in any compared conditions would be necessary before such a supplementary comparison. The case-level audit retains full questions/responses, evidence, null choices and uncertainties; private identifier linkage is stored separately.

\end{document}